\documentclass[]{fairmeta}
\usepackage{amsmath}
\usepackage{wrapfig}
\usepackage{amssymb}
\usepackage{tcolorbox}
\tcbuselibrary{breakable}
\usepackage{graphicx,xcolor}
\usepackage{tcolorbox}
\usepackage{float}
\usepackage{xspace}
\usepackage{pifont}
\tcbuselibrary{skins,breakable}

\newcommand{\best}[1]{{\bfseries #1}}
\newcommand{\second}[1]{\underline{#1}}

\newcommand{\usname}{TurboRUA}
\newcommand{\us}{\usname\xspace}

\newcommand{\ussft}{\usname~(SFT)\xspace}
\newcommand{\usrl}{\usname~(RL)\xspace}
\newcommand{\pear}{PEAR\xspace}
\newcommand{\gpt}{GPT-6 Astra\xspace}
\newcommand{\gptsol}{GPT-6.1 Sol\xspace}
\newcommand{\fable}{Claude Fable 5.2\xspace}
\newcommand{\qwen}{Qwen3.8-27B\xspace}
\newcommand{\qwenbase}{Qwen3.5-4B\xspace}

\newcommand{\neso}{Neso\xspace}
\newcommand{\nesofour}{Neso-4B\xspace}

\newcommand{\captainfour}{CaPtain-4B\xspace}
\newcommand{\fastruafour}{Fast-RUA-4B~(SFT)\xspace}
\newcommand{\libero}{LIBERO\xspace}
\newcommand{\liberoplus}{LIBERO-Plus\xspace}

\newcommand{\liberopara}{LIBERO-Para\xspace}

\newcommand{\cmark}{\ding{51}}
\newcommand{\xmark}{\ding{55}}

\title{Think Faster, Act Better: Scaling Down Tool-Free Robot-Use Agents}

\author[1,*]{Dengming~Zhang}
\author[1,2,*]{Jun-Tao~Tang}
\author[3]{Kengyi~Wang}
\author[1]{Xiru~Hu}
\author[1]{Chenyu~Wang}
\author[1]{Minghao~Liu}
\author[1]{Enrong~Xie}
\author[1]{Yilin~Yang}
\author[1,\dagger]{Mingda~Chen}
\affiliation[1]{Shanghai Jiao Tong University}
\affiliation[2]{Nanjing University}
\affiliation[3]{Fudan University}
\contribution[*]{Equal contribution}
\contribution[\dagger]{Corresponding author}

\abstract{
Tool-free robot-use agents (RUAs) enable vision-language models
(VLMs) to control robots directly without relying on auxiliary
tools. Despite their promising generalization capabilities,
achieving effective tool-free robot use with compact models remains
challenging, limiting their practical deployment. We present \us,
a framework for scaling down tool-free RUAs while improving both
performance and efficiency. Our approach combines supervised
fine-tuning on diverse teacher, expert, and student trajectories,
online reinforcement learning with task progress and efficiency
signals, and test-time context management for long-horizon
interactions. Our 4B model requires only 344 A100 GPU-hours of
training, nearly 76\% less training compute than existing approaches,
and achieves a state-of-the-art success rate of 74.7\% on \libero
among 4B RUAs, including both tool-free and tool-augmented approaches.
It also slightly surpasses 27B \pear (74.4\%) while running
3.6$\times$ faster on a single consumer GPU. Moreover, \us
outperforms both larger tool-free RUAs and similarly sized
tool-augmented RUAs under unseen perturbations and instruction
paraphrases. Further analysis reveals that tool-free reasoning
facilitates self-correction and failure recovery, whereas external
tool calls can reinforce and propagate upstream errors.
Our findings demonstrate that compact tool-free RUAs can think
faster and act better while requiring substantially less training
compute.
}

\correspondence{Dengming Zhang (\email{dengmingzhang@sjtu.edu.cn}), Mingda Chen (\email{mingdachen@sjtu.edu.cn})}
\metadata[Project Page]{\url{https://littleor.github.io/TurboRUA}}
\metadata[Code]{\url{https://github.com/Littleor/TurboRUA}}
\metadata[Model \& Data]{\url{https://huggingface.co/collections/336labs/turborua}}
\date{\today}

\begin{document}
\maketitle

\begin{figure*}[t]
  \centering
  \includegraphics[width=\textwidth]{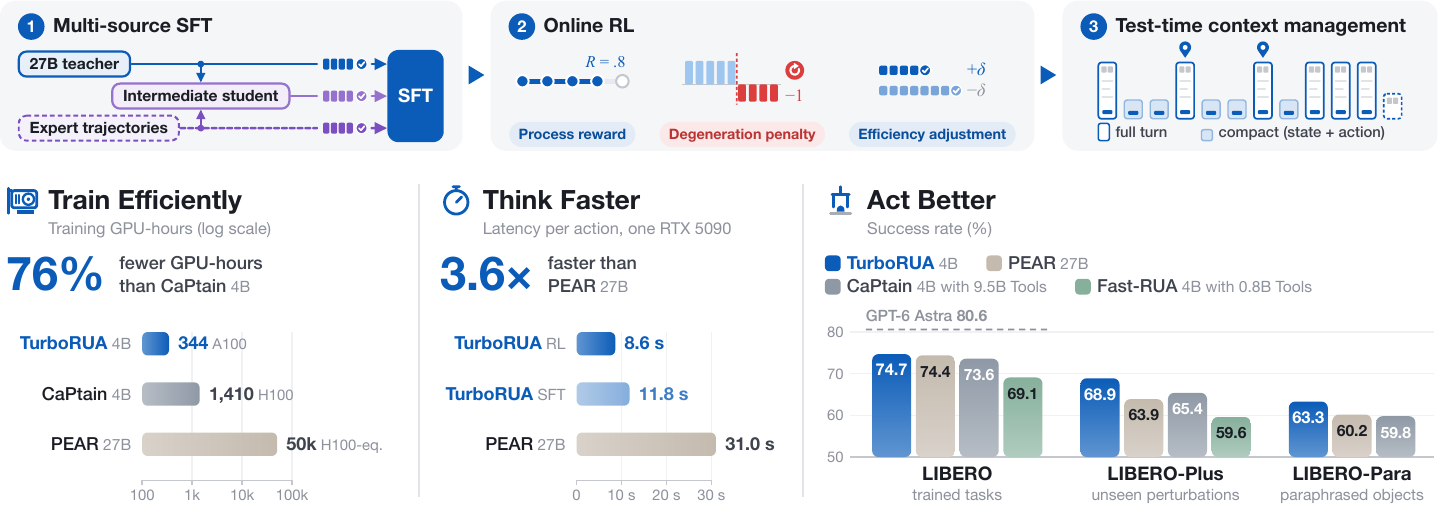}
  \caption{\textbf{Overview of \us.}
\emph{Top:} \us combines SFT on teacher, expert, and student
trajectories, online RL with process, degeneration, and efficiency
signals, and test-time context management.
\emph{Bottom:} With only 344 A100 GPU-hours of training, \us
achieves 3.6$\times$ faster inference than 27B \pear \citep{pear} on a single
RTX 5090 while matching its performance on \libero \citep{libero} and exhibiting
stronger generalization on \liberoplus \citep{liberoplus} and \liberopara \citep{liberopara}.
Baseline training costs are taken from
\citet{captain,pear}.
Results are reported for \usrl unless marked SFT.
The dashed line indicates \gpt performance reported by \citet{pear}.}
  \label{fig:overview}
\end{figure*}

\section{Introduction}
\label{sec:intro}

Robot-use agents (RUAs) have recently emerged as a promising paradigm
for generalist robot manipulation, in which general-purpose
vision-language models (VLMs) reason over visual observations and
robot states to directly generate robot control commands~\citep{isola2026rua,pear}.
Recent studies~\citep{zhang2026astra,yang2026astranomy,liu2026roboicl,
sensenova2026astra} have demonstrated remarkable robot-use capabilities
of frontier proprietary models such as \gpt~\citep{gpt6astra} and
\fable~\citep{anthropic2026fable}. However, their substantial computational
demands and high inference latency limit their practical deployment,
as the robot must wait for the model to reason before executing
each action.

To address these limitations, recent work has explored using smaller
open-weight VLMs as robot policies. While many approaches delegate
embodied capabilities to auxiliary tools~\citep{captain,guo2026fastrua},
an alternative direction seeks to internalize these capabilities
within the VLM itself. We refer to such agents as \emph{tool-free
RUAs}. A representative work in this direction is \pear~\citep{pear},
which trains a 27B open-weight reasoning model through reinforcement
learning (RL) in simulation. Despite its strong performance,
deploying a 27B reasoning model remains computationally expensive,
while existing smaller tool-free RUAs struggle to achieve strong
performance across diverse manipulation tasks. We therefore ask:
\emph{can we scale down tool-free RUAs to make them think faster
while also acting better?}

Scaling down tool-free RUAs presents challenges in both training
and inference. During training, smaller VLMs exhibit limited initial
robot-use capabilities, making direct RL impractical due to extremely
sparse positive learning signals. During inference, they struggle
to reason effectively over long interaction histories, while verbose
reasoning further limits their efficiency. To address these challenges,
we introduce \us, a framework that enables a 4B VLM to achieve fast
and effective tool-free robot use through two stages of training
and improved context management at inference time.
In the first stage, we bootstrap the model through supervised
fine-tuning (SFT) on a diverse dataset comprising teacher trajectories,
expert trajectories, and student trajectories. This approach improves
both data coverage and the initial robot-use capabilities of the model,
providing a strong starting point for subsequent RL.

In the second stage, we employ online RL to further improve robot-use
capabilities and efficiency. Specifically, we introduce three
complementary mechanisms: a \emph{process reward} that provides
fine-grained supervision through intermediate task milestones;
a \emph{token-level penalty} that penalizes tokens from
the onset of degenerate behaviors, such as repetition and formatting
errors; and an \emph{efficiency adjustment} that encourages the agent
to accomplish tasks with fewer actions and control steps.

Finally, at inference time, \us employs a context management strategy
to accelerate decoding and facilitate reasoning over long interaction
histories. Specifically, we retain the initial scene, recent turns,
and sink turns (those associated with potential task progress) in full,
while compacting other turns into concise textual representations
of robot states and actions.

In our experiments, we use \qwenbase~\citep{qwen3.5} as the backbone
and construct an SFT dataset of 3.2K trajectories from
\libero~\citep{libero}. We evaluate \us against a range of strong
RUA baselines on \libero, unseen perturbations
(\liberoplus;~\citealp{liberoplus}), and object-reference paraphrases
(\liberopara;~\citealp{liberopara}), as well as single-GPU inference
efficiency. Our main findings and contributions are as follows:

\begin{itemize}
    \item \textbf{State-of-the-art performance among 4B RUAs.}
    Our model achieves 74.7\% success on \libero, outperforming
    existing 4B RUAs in both tool-free and tool-augmented settings.
    It also slightly surpasses 27B \pear (74.4\%) with less than
    one-sixth of its parameters.

    \item \textbf{Efficient training and inference.}
    Our model requires only 344 A100 GPU-hours to train, nearly
    76\% less training compute than existing approaches, and
    achieves 3.6$\times$ faster inference than 27B \pear on a
    single RTX 5090. Beyond model downsizing, our RL method reduces
    reasoning tokens by 27\% and per-action latency from 11.8\,s
    to 8.6\,s, while improving task success from 72.3\% to 74.7\%.

    \item \textbf{Strong generalization.}
    Our model achieves the highest success rate on \liberoplus
    and \liberopara, outperforming both larger tool-free RUAs
    and similarly sized tool-augmented RUAs. Further analysis
    reveals that tool-free reasoning facilitates self-correction
    and failure recovery, whereas external tool calls can
    reinforce and propagate upstream errors.

    \item \textbf{Open-source data, models, and pipeline.}
    We publicly release our training datasets, model checkpoints,
    and training and inference pipeline to support open research
    on tool-free RUAs.
\end{itemize}

\section{Related Work}
\label{sec:related}

\subsection{Robot Policy Learning}

Recent advances in robot policy learning have largely followed two
architectural paradigms: vision-language-action models (VLAs) and
world action models (WAMs). VLAs adapt pretrained VLMs to predict robot actions through action
tokenization~\citep{rt2,openvla} or dedicated action
experts~\citep{pi0,pi05,gr00tn1}.
WAMs instead leverage pretrained video generation models to jointly
predict future observations and robot actions~\citep{uva,cosmospolicy,
dreamzero,gigaworld}.

Both paradigms specialize foundation models into robot-specific
policies, often exhibiting limited generalization under unseen
perturbations~\citep{liberopro,liberoplus}.
In contrast, RUAs treat robot control as an
additional capability of general-purpose VLMs, leveraging their
inherent reasoning and generalization abilities without requiring
robot-specific model architectures~\citep{isola2026rua,pear}.

\subsection{Robot-Use Agents}

Existing RUAs can be broadly categorized into two paradigms based
on whether the capabilities required for robot use are externalized
into auxiliary tools or internalized within the VLM itself.

\textbf{Tool-Augmented RUAs.}
These approaches delegate embodied capabilities to auxiliary tools,
leaving the VLM primarily responsible for reasoning and tool orchestration. Existing work employs pretrained VLAs or learned
skills for action execution~\citep{harnessvla,sensenova2026astra,
galbot2026astra,chunkact}, combines perception and planning tools
through code generation~\citep{cap,capx,aspire,ora2026,robok1},
or leverages external perception models for spatial grounding
while retaining action generation within the VLM~\citep{captain,
guo2026fastrua,solve}. While many approaches directly prompt
frontier proprietary models~\citep{openrua,aspire,robok1,pyrualean,solve},
recent work has explored post-training smaller open-weight models
within tool-augmented harnesses~\citep{captain,guava,tinyastral,
agenticroborl,roboharnessrl,robomopd,guo2026fastrua}.
Although externalizing embodied capabilities reduces the reasoning
burden on VLMs, it introduces additional system dependencies.
Our experiments further reveal that separating semantic reasoning
from perception can hinder generalization due to cascading errors
across tool calls.

\textbf{Tool-Free RUAs.}
In contrast, tool-free RUAs internalize embodied capabilities within
the VLM itself, without relying on auxiliary tools. While early
work primarily leverages the robot-use capabilities of frontier
proprietary models~\citep{yang2026astranomy,zhang2026astra,
liu2026roboicl,anthropic2026fable}, \pear~\citep{pear} demonstrates
that such capabilities can be acquired by a 27B open-weight model
through online RL in simulation. Recent work has explored smaller
tool-free RUAs, including 9B EmbodyAgent~\citep{embodyagent}
and 4B \neso~\citep{neso}, but their training remains limited
to a narrow range of manipulation tasks. Our work instead focuses
on scaling down generalist tool-free RUAs while improving both
training and inference efficiency.
\section{Preliminaries}
\label{sec:preliminaries}
\begin{figure*}[t]
  \centering
  \includegraphics[width=\textwidth]{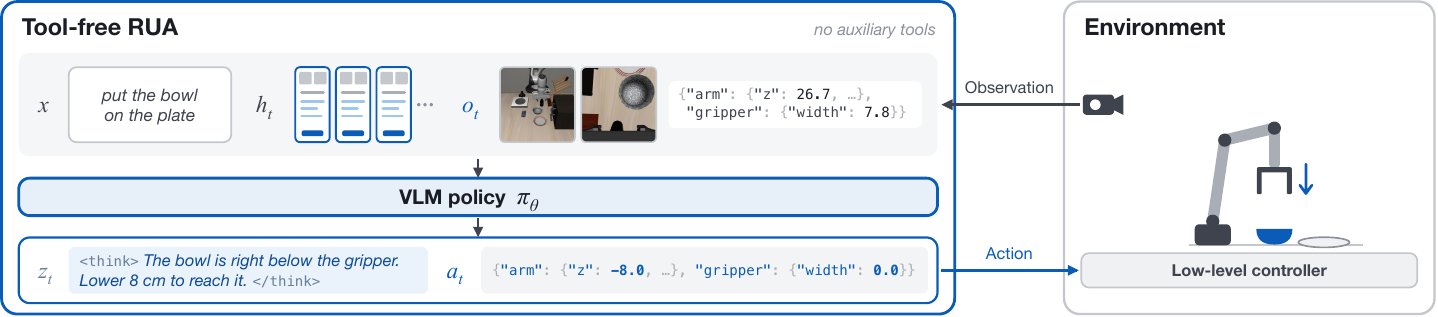}
  \caption{\textbf{Illustration of a tool-free RUA.}
At each turn $t$, the VLM policy $\pi_\theta$ conditions on the
task instruction $x$, interaction history $h_t$, and current
observation $o_t=(\mathcal{I}_t,q_t)$ to generate a reasoning
trace $z_t$ followed by a JSON-formatted action $a_t$, which is
executed by the low-level robot controller.}
  \label{fig:toolfree}
\end{figure*}

\textbf{Problem Formulation.}
A RUA controls a robot to accomplish a task specified
by a language instruction $x$ through interactions with
the environment. At each turn $t$, the agent receives an observation
$o_t=(\mathcal{I}_t,q_t)$, where
$\mathcal{I}_t=(I_t^1,\ldots,I_t^n)$ contains RGB images from $n$
camera views and $q_t$ is a textual representation of the robot state
(e.g., end-effector pose and gripper state). The agent then generates
an action $a_t$ specifying an incremental change in the robot state,
such as moving the end-effector or opening or closing the gripper.
Upon executing $a_t$, the environment returns the next observation
$o_{t+1}$. An episode $\tau$ terminates after $T$ turns when the task
succeeds, the control step or token budget is exhausted, or the policy
fails to produce a valid action. In simulation, task success
$R_{\mathrm{succ}}(\tau)\in\{0,1\}$ is determined by the simulator
according to the task's goal predicates. Our objective is to learn
a policy $\pi$ that maximizes the expected task success
$\mathbb{E}_{\tau\sim\pi}[R_{\mathrm{succ}}(\tau)]$ across tasks
and initial states while minimizing per-action inference latency.

\textbf{Tool-Free RUAs.}
In tool-free RUAs, a VLM directly serves as the robot policy,
generating robot actions in text without relying on auxiliary tools
(see \cref{fig:toolfree}). At each turn $t$, conditioned on the
instruction $x$, current observation $o_t$, and interaction history
$h_t=(o_s,z_s,a_s)_{s<t}$, the policy generates a reasoning trace
$z_t$ followed by an action $a_t$ represented as a JSON object:
\begin{equation}
    (z_t,a_t)
    \sim \pi_\theta(\cdot\mid x,o_t,h_t),
    \label{eq:prelim_policy}
\end{equation}
where $\pi_\theta$ denotes the VLM parameterized by $\theta$.
An episode is thus represented as a trajectory
$\tau=(o_t,z_t,a_t)_{t=1}^{T}$.
Since the robot executes an action only after the model completes
its response, the length of the reasoning trace $z_t$ directly
affects the latency of each interaction turn. At the token level,
we denote the sequence of tokens generated by the policy throughout
an episode as $(y_1,\ldots,y_L)$, where $L$ is the total number
of generated tokens.
\section{\us}
\label{sec:method}
Prior work trains tool-free RUAs through online RL
in simulation \citep{pear}. However, this approach requires a substantial number
of rollouts and is particularly challenging for smaller VLMs due to
their sparse positive learning signals. We therefore introduce \us,
a framework for efficient training and inference of 4B tool-free RUAs.
Our framework consists of two training stages, supervised fine-tuning and reinforcement learning,
along with a context management strategy to improve inference efficiency
and performance on long-horizon tasks. We detail each component below.

\begin{figure*}[t]
  \centering
  \includegraphics[width=\textwidth]{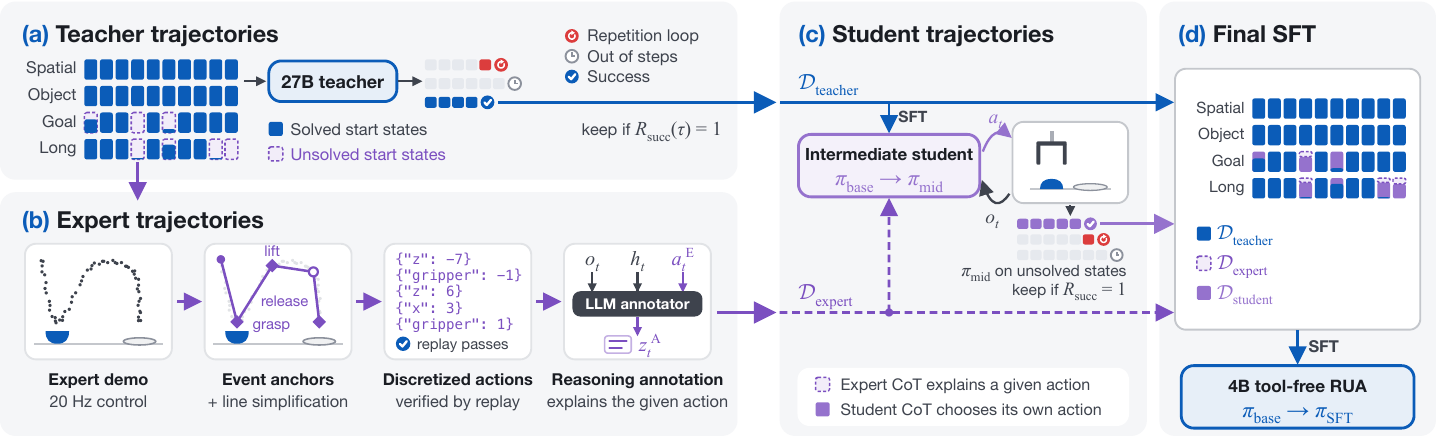}
  \caption{\textbf{Overview of the first-stage SFT pipeline of \us.}
(a) Successful teacher rollouts form $\mathcal{D}_{\mathrm{teacher}}$.
(b) For challenging instances that the teacher RUA fails to solve,
we construct $\mathcal{D}_{\mathrm{expert}}$ through action discretization,
simulation replay verification, and reasoning annotation.
(c) An intermediate student RUA trained on both teacher and expert
trajectories generates additional successful rollouts to form
$\mathcal{D}_{\mathrm{student}}$.
(d) The base model $\pi_{\mathrm{base}}$ is fine-tuned on the combined
dataset $\mathcal{D}_{\mathrm{teacher}}\cup
\mathcal{D}_{\mathrm{expert}}\cup\mathcal{D}_{\mathrm{student}}$
to obtain $\pi_{\mathrm{SFT}}$.}
  \label{fig:sft}
\end{figure*}

\subsection{Supervised Fine-Tuning}
\label{sec:method:sft}\label{sec:method:distillation}

We collect SFT data from three complementary sources to improve data coverage: teacher trajectories, expert trajectories, and student trajectories. Teacher trajectories are collected from existing tool-free RUAs and provide a strong foundation for learning robot-use capabilities, but often lack coverage of challenging tasks. Expert trajectories complement this coverage but may follow a different distribution from model-generated trajectories. To bridge this distribution gap, we train an intermediate student model on both teacher and expert trajectories and collect additional trajectories by letting the student interact directly with the environment.

\textbf{Teacher Trajectories.}
We collect teacher trajectories by rolling out an existing tool-free RUA (\pear in our experiments)
in simulation. At each turn, the teacher generates a reasoning trace
followed by an action, conditioned on the task instruction, current
observation, and interaction history. We retain only trajectories that
successfully complete the task (see \cref{app:teacher_rejection_sampling}).
Given teacher trajectories $\tau_i=(o_{i,t},z_{i,t},a_{i,t})_{t=1}^{T_i}$
under instructions $x_i$, the resulting dataset is
\begin{equation}
    \mathcal{D}_{\mathrm{teacher}}
    =
    \left\{
        (x_i,\tau_i)
        \;\middle|\;
        R_{\mathrm{succ}}(\tau_i)=1
    \right\}.
    \label{eq:first_stage_sampling}
\end{equation}

\textbf{Expert Trajectories.}
To improve coverage of challenging tasks that the teacher fails
to solve, we collect expert trajectories from robot demonstrations
provided by the simulator and rollouts of pretrained robot
policies.\footnote{We use $\pi_{0.5}$~\citep{pi05},
Fast-WAM~\citep{fastwam}, and OpenVLA-OFT~\citep{openvlaoft}
as expert policies.}
Since these trajectories typically consist of smooth, continuous
movements, we convert them into discrete robot actions through
rule-based discretization with human assistance and verify their validity through
simulation replay (see \cref{app:expertdemo} for details).
We then employ a frontier language model (\gptsol in our
experiments) to sequentially annotate each action with a
corresponding reasoning trace.
Specifically, given an expert action $a_t^{\mathrm{E}}$, the
corresponding reasoning trace is generated as
\begin{equation}
    z_t^{\mathrm{A}}
    \sim q_{\mathrm{C}}
    \left(
        \cdot \mid x,o_t,h_t,a_t^{\mathrm{E}}
    \right),
    \label{eq:reasoning_annotation}
\end{equation}
where $q_{\mathrm{C}}$ denotes the prompted annotator and $h_t$
is the preceding interaction history. Pairing the annotated
reasoning traces with the corresponding expert actions yields
trajectories
$\tau^{\mathrm{A}}=(o_t,z_t^{\mathrm{A}},a_t^{\mathrm{E}})_{t=1}^{T}$,
which constitute the expert dataset $\mathcal{D}_{\mathrm{expert}}$.

\textbf{Student Trajectories.}
While expert trajectories broaden task coverage, their distribution
may differ from that of teacher trajectories.\footnote{Unlike the
teacher, which generates reasoning traces before predicting actions,
the annotator generates reasoning traces conditioned on the expert
actions $a_t^{\mathrm{E}}$. Despite our efforts to imitate the
teacher's reasoning process, distributional differences remain
(see \cref{app:student-analysis} for further analysis).}
To bridge this distribution gap, we train an intermediate student
$\pi_{\mathrm{mid}}$ on both teacher and expert trajectories.
We then use the intermediate student to generate additional
trajectories by interacting with the simulator on tasks that the
teacher fails to solve:
\begin{equation}
    \begin{aligned}
        \pi_{\mathrm{mid}}
        &= \operatorname{SFT}
        \left(
            \pi_{\mathrm{base}},
            \mathcal{D}_{\mathrm{teacher}}\cup\mathcal{D}_{\mathrm{expert}}
        \right), \\
        (z_t,a_t)
        &\sim \pi_{\mathrm{mid}}
        \left(
            \cdot \mid x,o_t,h_t
        \right),
    \end{aligned}
    \label{eq:student_bootstrapping}
\end{equation}
where $\pi_{\mathrm{base}}$ denotes the pretrained VLM.
Let $\tau_i^{\mathrm{mid}}$ denote a trajectory generated by
$\pi_{\mathrm{mid}}$. We retain only successful trajectories
to construct the student dataset:
\begin{equation}
    \mathcal{D}_{\mathrm{student}}
    =
    \left\{
        (x_i,\tau_i^{\mathrm{mid}})
        \;\middle|\;
        R_{\mathrm{succ}}(\tau_i^{\mathrm{mid}})=1
    \right\}.
    \label{eq:second_stage_sampling}
\end{equation}

\begin{figure*}[t]
  \centering
  \includegraphics[width=\textwidth]{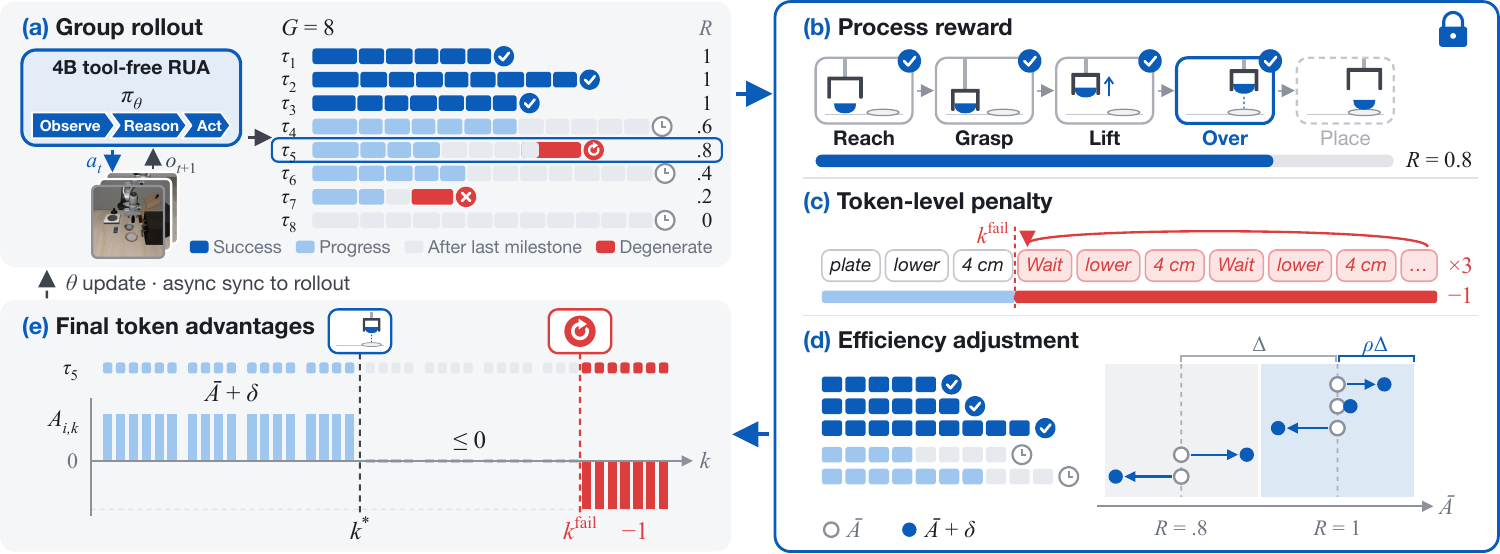}
  \caption{\textbf{Overview of the second-stage RL pipeline of \us.}
(a)~The left panel illustrates a single interaction with the simulator,
where executing action $a_t$ yields the next observation $o_{t+1}$.
In the group rollouts (right panel), each block represents one turn
of reasoning and action. Each episode is then scored by the reward function.
(b)~The process reward provides partial credit based on the furthest
milestone reached.
(c)~Detected repetition terminates the episode, and all tokens from
the onset $k_i^{\mathrm{fail}}$ receive an advantage of $-1$.
(d)~For episodes with the same outcome, an efficiency offset $\delta$
adjusts their advantages to favor fewer actions. The offset is bounded
within $\pm\rho\Delta$ to preserve the relative ranking of advantages
across different outcome levels.
(e)~The token boundaries $k_i^\star$ and $k_i^{\mathrm{fail}}$
partition an episode into up to three regions: a prefix receiving
the adjusted advantage, a suffix with advantages capped at zero,
and a degenerate tail receiving a fixed advantage of $-1$.}
  \label{fig:rl}
\end{figure*}

\subsection{Reinforcement Learning}
\label{sec:method:rl}

Starting from the SFT model, we further refine the policy
$\pi_\theta$ through online RL in simulation. Our approach builds
upon the RL recipe of \pear~\citep{pear}, with several modifications
tailored to smaller RUAs. We describe the main differences below
and provide a comprehensive comparison in \Cref{tab:rl-vs-pear}.

Our training objective follows GRPO~\citep{deepseekmath} and is formulated as
\begin{equation}
    \mathcal{L}_{\mathrm{RL}}(\theta)
    =
    \mathbb{E}_{\{\tau_i\}_{i=1}^{G}}
    \!\left[
        \frac{1}{G}\sum_{i=1}^{G}
        \frac{1}{L_i}\sum_{k=1}^{L_i}
        \left(
            -A_{i,k}
            \Bigl(
                \log \pi_\theta
                \bigl(y_{i,k}\mid x,\tau_{i,<k}\bigr)
                - b^{\mathrm{sc}}_{i,k}(\theta)
            \Bigr)
            + \beta_{\mathrm{KL}}\,
            d^{\mathrm{KL}}_{i,k}(\theta)
        \right)
    \right],
    \label{eq:rl_objective}
\end{equation}
where $G=8$ is the number of rollouts in each group, $L_i$ is
the number of tokens generated in the $i$-th rollout,
$\tau_{i,<k}$ denotes the interaction history, including
observations and previously generated tokens, and $A_{i,k}$
is the advantage assigned to the $k$-th generated token. $b^{\mathrm{sc}}_{i,k}(\theta)$ is the score centering term following \citet{scorecentering,pear}.
The KL regularization coefficient is set to
$\beta_{\mathrm{KL}}=0.01$, and the token-level KL divergence
estimator is defined as
$d^{\mathrm{KL}}_{i,k}(\theta)=r_{i,k}-\log r_{i,k}-1$,
where
$r_{i,k}=\pi_{\mathrm{ref}}(y_{i,k}\mid x,\tau_{i,<k})/
\pi_\theta(y_{i,k}\mid x,\tau_{i,<k})$, with the frozen SFT model
$\pi_{\mathrm{SFT}}$ as the reference policy $\pi_{\mathrm{ref}}$.

Below, we describe how we compute process rewards and construct
token-level advantages to improve both task performance and
efficiency.

\textbf{Process Reward.}
Inspired by process supervision in language model
reasoning~\citep{uesato2022solving} and dense reward learning
in robotic manipulation~\citep{ma2022vip}, we leverage privileged
simulator states to provide fine-grained feedback on intermediate
task progress. Specifically, using large language models and
built-in simulator functions, we automatically decompose each
task into a set $\mathcal{K}$ of ordered milestone chains,
where each milestone corresponds to the completion of an
intermediate subgoal. Milestones must be completed in the
specified order to receive rewards.\footnote{For example,
placing an object into an initially closed container counts
only after the container has been opened and while it remains
open. See \Cref{app:rl-milestones} for details on milestone
construction and verification in \libero.}

For each milestone chain $c\in\mathcal{K}$, let $m_{i,c}$
denote the furthest milestone reached in episode $\tau_i$.
Assuming that the episode starts from a fresh initial
state,\footnote{We provide additional details on reward
computation for episodes initialized at intermediate milestones
in \cref{app:rl-milestones}.}
we define the process reward as
\begin{equation}
    R(\tau_i)
    =
    \begin{cases}
        1, & \text{if } R_{\mathrm{succ}}(\tau_i)=1, \\[3pt]
        \dfrac{1}{|\mathcal{K}|}
        \displaystyle\sum_{c\in\mathcal{K}}
        \frac{\operatorname{loc}(m_{i,c})}{|c|},
        & \text{otherwise,}
    \end{cases}
    \label{eq:process_reward}
\end{equation}
where $\operatorname{loc}(m_{i,c})$ denotes the position of
the milestone within chain $c$ (zero if no milestone is reached),
and $|c|$ denotes the number of milestones in the chain.
The resulting reward $R(\tau_i)\in[0,1]$ provides partial
credit for unsuccessful episodes according to their task progress.

\textbf{Token-Level Advantage Assignment.}
Applying a uniform advantage to all tokens in a rollout fails
to distinguish reasoning and actions that contribute to task
progress from those that lead to subsequent failures.
We therefore introduce two token boundaries for each
episode $\tau_i$:
\begin{itemize}
    \item $k_i^\star$: the index of the last generated token
    in the turn $t_i^\star$ that achieves the furthest
    milestone progress.
    \item $k_i^{\mathrm{fail}}$: the index of the first token
    flagged by a deterministic rule-based detector for
    degenerate behaviors, such as repetition or formatting
    errors 
    (see \cref{app:rl-degeneration} for more details on the detector). For episodes without degeneration,
    $k_i^{\mathrm{fail}}=+\infty$.
\end{itemize}

Following Dr.~GRPO~\citep{drgrpo}, we first compute the base advantage by centering the process
reward within each rollout group, but without normalizing by the group standard deviation:
\begin{equation}
    A_i^{\mathrm{base}}
    =
    R(\tau_i)-\frac{1}{G}\sum_{j=1}^{G}R(\tau_j).
\end{equation}
Let $\mathcal{F}_{\mathrm{env}}$ denote the set of episodes
that terminate solely due to reaching the simulator's control
step limit, without exhibiting degenerate generation.
For these episodes, we floor the base advantage at zero
to avoid penalizing valid reasoning and actions solely
because the step limit is reached:
\begin{equation}
    \bar{A}_i
    =
    \begin{cases}
        \max\!\bigl(A_i^{\mathrm{base}},\,0\bigr),
        & \text{if } i\in\mathcal{F}_{\mathrm{env}}, \\[3pt]
        A_i^{\mathrm{base}},
        & \text{otherwise.}
    \end{cases}
    \label{eq:base_advantage}
\end{equation}

The two token boundaries partition each rollout into up to
three regions. Tokens up to $k_i^\star$ receive a prefix
advantage incorporating both task progress and efficiency,
as described below. Tokens generated after $k_i^\star$
receive only non-positive advantages, as they do not
contribute to further milestone progress. Finally, tokens
from $k_i^{\mathrm{fail}}$ onward receive a fixed advantage
of $-1$ to explicitly penalize degenerate generation.

\textbf{Efficiency-Oriented Advantage Adjustment.}
Inspired by efficiency-oriented rewards in robotic
manipulation~\citep{kalashnikov2018scalable} and language
model reasoning~\citep{arora2026training,kimik15}, we further
adjust the advantages to encourage efficient task execution.
We adapt this idea to RUAs in two aspects.
First, since every robot action requires a round of
autoregressive reasoning, we encourage both fewer generated
actions $n_i^{\mathrm{act}}$ and fewer simulator control
steps $n_i^{\mathrm{sim}}$. Both quantities are measured
up to task completion for successful episodes and up to
$t_i^\star$ for unsuccessful episodes.
Second, to ensure that efficiency remains secondary to task
performance, we compare episodes with the same reward and
introduce an efficiency offset $\delta_i$ without altering
the ranking induced by task progress
(see \cref{app:rl-efficiency}).

Combining the process reward and efficiency adjustment,
we obtain the prefix advantage
\begin{equation}
    A_i^{\mathrm{pre}}
    =
    \begin{cases}
        \max\!\bigl(\bar{A}_i+\delta_i,\,0\bigr),
        & \text{if } i\in\mathcal{F}_{\mathrm{env}}, \\[3pt]
        \bar{A}_i+\delta_i,
        & \text{otherwise.}
    \end{cases}
    \label{eq:prefix_advantage}
\end{equation}
The final token-level advantages are then computed as
\begin{equation}
    A_{i,k}
    =
    \begin{cases}
        A_i^{\mathrm{pre}},
        & k\le k_i^\star
        \text{ and } k<k_i^{\mathrm{fail}}, \\[3pt]
        \min\!\bigl(A_i^{\mathrm{base}},\,0\bigr),
        & k_i^\star<k<k_i^{\mathrm{fail}}, \\[3pt]
        -1,
        & k\ge k_i^{\mathrm{fail}}.
    \end{cases}
    \label{eq:token_advantage}
\end{equation}
Together, these mechanisms encourage task progress, discourage
degenerate generation, and favor efficient task execution.

\begin{figure*}[t]
  \centering
  \includegraphics[width=\textwidth]{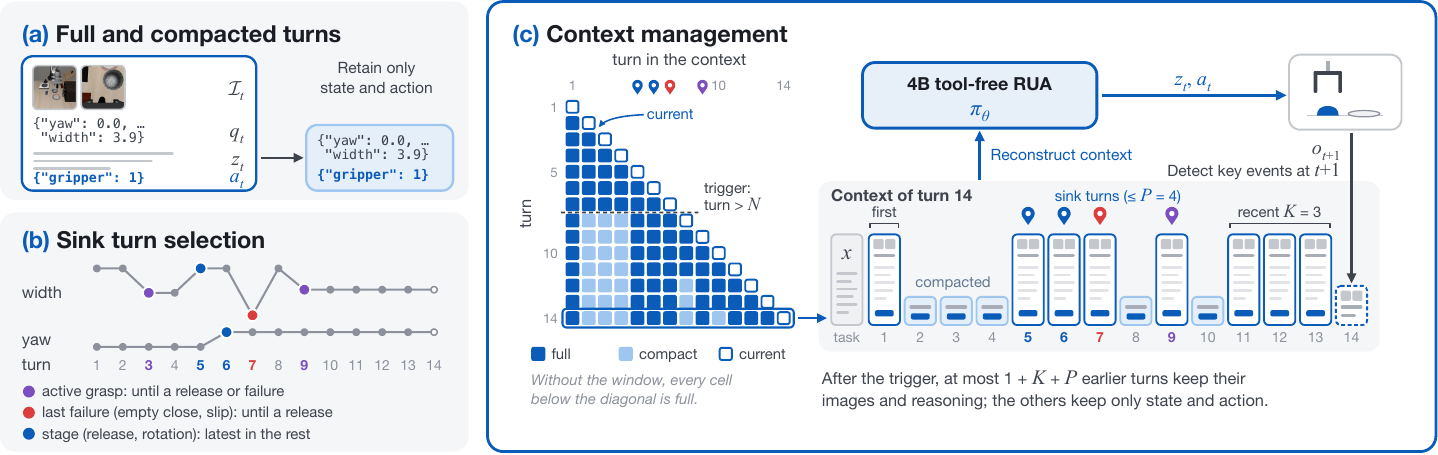}
  \caption{\textbf{Test-time context management.}
(a)~A full turn retains camera images $\mathcal{I}_t$, robot state
$q_t$, reasoning trace $z_t$, and action $a_t$, whereas a compacted
turn retains only the textual state $q_t$ and action $a_t$.
(b)~Sink turns are identified based on key events, with slots
allocated to the active grasp until a release or failure,
the latest failure until a release, and the most recent key
events in the remaining slots.
(c)~Once context management is activated, the context is reconstructed
at each turn. The system prompt, task instruction $x$, initial turn,
up to $P$ sink turns, and the $K$ most recent turns are retained
in full, while all other turns are compacted.}
  \label{fig:context}
\end{figure*}

\subsection{Test-Time Context Management}
\label{sec:method:context}

In tool-free RUAs, each turn conditions on the entire interaction
history, where every previous turn contains $n$ camera images,
a textual robot state, a reasoning trace, and an action. The context
can therefore grow prohibitively long, particularly for tasks
involving complex operations, multiple objects, or multiple goals.
Such long contexts not only increase inference latency but also
pose challenges for smaller VLMs, which tend to struggle with
long-horizon reasoning. To address these issues, we introduce
a context compaction strategy at inference time (see \cref{fig:context}).

Our strategy partitions the interaction history into two regions:
(1) the initial turn and the most recent $K$ turns, which are
retained in full; and (2) the intermediate turns, which are
compacted by retaining only textual robot states and actions
while discarding camera images and reasoning traces. Among the
intermediate turns, we further identify up to $P$ \emph{sink turns}
associated with significant changes in task progression and retain
them in full. This strategy is activated only when the interaction
history exceeds $N$ turns.

Specifically, we identify a sink turn when its robot state reflects
a significant change resulting from a key event in the preceding
turn. We define five types of key events that cover common object
manipulation operations and can be readily extended to other tasks:
\begin{enumerate}
    \item \emph{grasp}, where an open gripper closes onto an object;
    \item \emph{release}, where a gripper holding an object reopens;
    \item \emph{empty close}, where an open gripper closes without
grasping an object;
\item \emph{slip}, where a gripper holding an object closes fully
without an opening command;
\item \emph{rotation}, where the wrist yaw changes by more than
0.5\,rad.
\end{enumerate}

To prioritize task-relevant events within the limited sink turn
budget, we reserve at most one slot for the most recent active
grasp until a subsequent release, slip, or empty close, and at
most one slot for the most recent failure event (empty close or
slip) until the next release. The remaining slots are allocated
to the most recent key events. This strategy retains information
about active grasps and unresolved failures while capturing
recent changes in task progression. Unlike the milestones used
for process rewards during RL, sink turns are identified solely
from robot states and actions in the interaction history, without
access to privileged simulator states. In our experiments, we
set $K=3$, $P=4$, and $N=20$.
\section{Experiments}
\label{sec:experiments}

We evaluate \us on \libero to assess in-distribution performance
and on \liberoplus to assess robustness to unseen perturbations.
We further compare tool-free and tool-augmented RUAs under
object-reference paraphrases in \liberopara, benchmark closed-loop
inference speed on a single consumer GPU, and conduct ablation
studies to examine the effectiveness of individual components
of our training recipe.

\subsection{Experimental Setup}
\label{sec:setup}

\textbf{Benchmarks.}
\libero~\citep{libero} comprises four suites (Spatial, Object,
Goal, and Long), each containing 10 tasks. Following
\pear~\citep{pear}, we evaluate each task across all 50 official
initial states, yielding 500 episodes per suite and 2,000 episodes
in total, to assess in-distribution performance.

\liberoplus~\citep{liberoplus} introduces perturbations to \libero
tasks along seven dimensions: camera viewpoint, robot initial state,
language instruction, lighting, background, sensor noise, and
object layout. We evaluate on a subset of 280 episodes covering
all 40 tasks, with one perturbed episode per task for each
dimension. Since none of the evaluated policies are trained on
\liberoplus, this benchmark assesses out-of-distribution robustness.

\liberopara~\citep{liberopara} introduces linguistic variations
to task instructions. To further compare tool-free and tool-augmented
RUAs under lexical and referential ambiguity, we evaluate on its
object-reference subset, comprising 259 paraphrased instructions
across 10 \libero-Goal tasks, including 98 addition/deletion,
87 contextual, and 74 habitual variants.

\textbf{Baselines.}
We compare \us with off-the-shelf VLMs, tool-augmented RUAs,
and tool-free RUAs. For off-the-shelf VLMs, we include
\gptsol~\citep{gpt61sol}, \gpt~\citep{gpt6astra} at medium
and maximum reasoning effort, and \qwen~\citep{qwen38},
the base model of \pear. These models are evaluated directly
as robot policies without auxiliary tools.

For tool-augmented RUAs, we include \captainfour~\citep{captain},
which generates Python code to invoke external perception tools
(SAM~3~\citep{sam3} and Molmo2~\citep{molmo2}) and motion primitives
using calibrated RGB-D observations, and
\fastruafour~\citep{guo2026fastrua}, which generates tool calls within a 3D perception harness.

For tool-free RUAs, we include \pear~\citep{pear}, a 27B model
trained through RL on \libero, at both \texttt{xhigh} and
\texttt{low} reasoning effort, and \nesofour~\citep{neso},
a 4B model distilled from \pear and trained exclusively on
\libero-Spatial. Notably, \captainfour, \nesofour, and \us
share the same \qwenbase backbone.

We obtain the \libero results for off-the-shelf VLMs and
\pear from \citet{pear} and independently evaluate
\captainfour, \fastruafour, \nesofour, and our models
on \libero.

\textbf{SFT data.}
Our SFT dataset comprises 3,288 training examples, including 2,263
teacher trajectories, 367 student trajectories, and 658 expert
examples. The teacher trajectories cover 1,734 distinct training
initial states. As trajectory sampling is performed in parallel
across multiple servers, some initial states yield multiple successful
rollouts. We retain the resulting 529 additional teacher trajectories
as separate training examples. The expert examples cover the
remaining 266 training initial states for which the teacher fails
to generate successful rollouts, and are derived from \libero
training demonstrations and rollouts of pretrained robot policies.
We retain different reasoning annotations of the same expert
trajectory as separate training examples.

\textbf{Our method.}
We report results for \us after SFT (\ussft) and after online RL
(\usrl). Both training stages are conducted on a single
8$\times$A100 node, requiring 8\,h (64 GPU-hours) for SFT and
35\,h (280 GPU-hours) for RL, amounting to a total training
cost of 344 A100 GPU-hours (see \cref{tab:training-compute}
for further details).

\textbf{Evaluation Metric.}
We report task success rate, the percentage of episodes in which the simulator verifies the task's goal predicates. Every episode is evaluated once in closed loop.

\subsection{Results on \libero}
\label{sec:results:libero}

\begin{table}[t]
  \centering
  \small
  \caption{\textbf{Success rate (\%) on \libero by suite.} Tools and Tool Size indicate whether a policy calls external models at inference and their total parameter count.
  Effort is a model's reasoning-effort setting.
  The best score in each column is in \best{bold} and the second best is \second{underlined}.}
  \label{tab:libero}
  \begin{NiceTabular}{lcccccccc}[cell-space-limits=2pt]
    \CodeBefore
    \rowcolor{metabg}{1}
    \Body
    \toprule
    Model & Tools & Tool Size & Effort & Spatial & Object & Goal & Long & Average \\
    \midrule
    \multicolumn{9}{l}{\textit{Off-the-shelf VLMs, without a harness}} \\
    \qwen & \xmark & -- & xhigh & 1.2 & 1.8 & 2.8 & 0.4 & 1.6 \\
    \gptsol & \xmark & -- & medium & 22.8 & 69.2 & 58.2 & 42.2 & 48.1 \\
    \gptsol & \xmark & -- & max & 78.8 & 83.4 & 76.8 & 65.8 & 76.2 \\
    \gpt & \xmark & -- & medium & 26.0 & 67.0 & 59.4 & 44.6 & 49.3 \\
    \gpt & \xmark & -- & max & 82.6 & 82.2 & 80.2 & 77.4 & 80.6 \\
    \midrule
    \multicolumn{9}{l}{\textit{Robot-use agents}} \\
    \pear (27B) & \xmark & -- & low & 30.4 & 35.9 & 18.9 & 2.5 & 21.9 \\
    \pear (27B) & \xmark & -- & xhigh & 85.8 & \best{97.0} & 61.4 & \best{53.2} & \second{74.4} \\
    \captainfour & \cmark & +9.5B & -- & \best{95.8} & 95.0 & 64.4 & 39.2 & 73.6 \\
    \fastruafour & \cmark & +0.8B & -- & 69.0 & 87.4 & \best{74.0} & 46.0 & 69.1 \\
    \nesofour & \xmark & -- & -- & 64.6 & 7.4 & 23.6 & 0.4 & 24.0 \\
    \ussft & \xmark & -- & -- & \second{87.6} & 95.2 & 63.2 & 43.0 & 72.3 \\
    \usrl & \xmark & -- & -- & 86.0 & \second{95.4} & \second{66.0} & \second{51.2} & \best{74.7} \\
    \bottomrule
  \end{NiceTabular}
\end{table}

\Cref{tab:libero} reports the success rates of different methods
across the four \libero suites.

\textbf{Matching a 27B tool-free teacher at 4B scale.}
SFT substantially improves the robot-use capabilities of \qwenbase,
raising its average success rate to 72.3\%.
Online RL further improves performance to 74.7\%, with the largest
gains on the more challenging Goal and Long suites.
Overall, our 4B model slightly surpasses its 27B teacher \pear
(74.4\%) while requiring substantially less training compute.
Notably, simply reducing the reasoning budget of \pear to
\texttt{low} effort leads to a substantial performance drop
(21.9\%), highlighting the importance of explicitly training
compact and efficient RUAs rather than reducing the reasoning
budget of larger models.

\textbf{Comparison with other 4B RUAs.}
\us achieves the highest overall success rate among existing
4B RUAs. Compared with the concurrent tool-free RUA \nesofour,
which is trained exclusively on \libero-Spatial, \us demonstrates
substantially stronger performance across all four suites,
highlighting the importance of diverse training trajectories
for generalist robot use. Despite relying solely on RGB
observations, \us also outperforms both tool-augmented baselines,
\captainfour and \fastruafour, without requiring external
perception models or calibrated depth observations.
The advantages of \us are particularly evident on the Long
suite, suggesting the effectiveness of tool-free reasoning
in complex multi-step tasks.

\textbf{Comparison with off-the-shelf VLMs.}
\us substantially outperforms off-the-shelf VLMs at medium
reasoning effort and approaches the performance of frontier
proprietary models at maximum reasoning effort.

\subsection{Robustness to Unseen Perturbations}
\label{sec:results:plus}

\begin{figure*}[t]
  \centering
  \includegraphics[width=\textwidth]{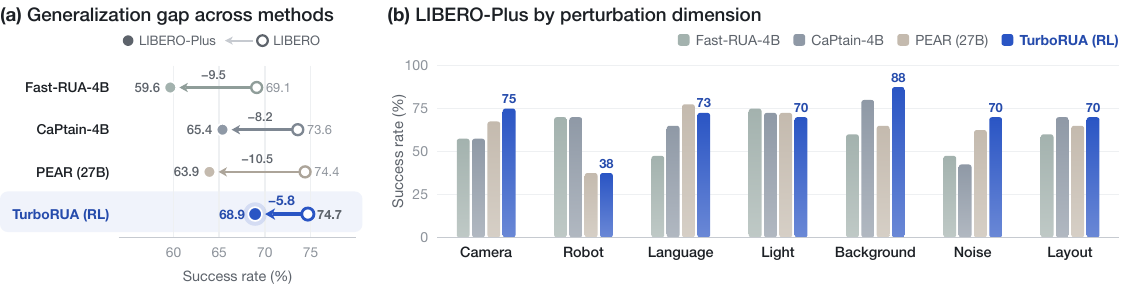}
  \caption{\textbf{Generalization to unseen perturbations.}
All methods are trained on \libero without exposure to \liberoplus
perturbations.
(a)~Generalization gap across methods, measured by the decrease
in success rate from \libero (hollow markers) to \liberoplus
(filled markers). \us achieves the highest overall success rate
and the smallest performance drop.
(b)~Success rates on \liberoplus across seven perturbation
dimensions (40 episodes per dimension).}
  \label{fig:robustness}
\end{figure*}

\begin{table}[t]
  \centering
  \small
  \caption{\textbf{Success rate (\%) on the 280-episode \liberoplus subset by perturbation dimension.} Each dimension contains 40 perturbed episodes (one per \libero task). No model is trained on \liberoplus. The best score in each column is in \best{bold} and the second best is \second{underlined}.}
  \label{tab:liberoplus}
  \setlength{\tabcolsep}{4.5pt}
  \begin{NiceTabular}{lcccccccc}[cell-space-limits=2pt]
    \CodeBefore
    \rowcolor{metabg}{1}
    \Body
    \toprule
    Model & Camera & Robot & Language & Light & Background & Noise & Layout & All \\
    \pear (27B) & 67.5 & 37.5 & \best{77.5} & \second{72.5} & 65.0 & 62.5 & 65.0 & 63.9 \\
    \captainfour & 57.5 & \best{70.0} & 65.0 & \second{72.5} & \second{80.0} & 42.5 & \best{70.0} & 65.4 \\
    \fastruafour & 57.5 & \best{70.0} & 47.5 & \best{75.0} & 60.0 & 47.5 & 60.0 & 59.6 \\
    \ussft & \best{77.5} & \second{40.0} & 70.0 & \best{75.0} & 70.0 & \second{67.5} & 65.0 & \second{66.4} \\
    \usrl & \second{75.0} & 37.5 & \second{72.5} & 70.0 & \best{87.5} & \best{70.0} & \best{70.0} & \best{68.9} \\
    \bottomrule
  \end{NiceTabular}
\end{table}

\Cref{fig:robustness} compares the performance of different RUAs
on \libero and \liberoplus, with detailed results across individual
perturbation dimensions reported in \cref{tab:liberoplus}.

\textbf{Strong generalization to unseen perturbations.}
Despite being trained exclusively on \libero, \usrl achieves
the highest overall success rate on \liberoplus (68.9\%),
outperforming both 27B \pear and existing 4B tool-augmented RUAs.
It also exhibits the smallest performance degradation
(5.8 percentage points) from \libero to \liberoplus.
Notably, online RL further improves out-of-distribution performance
from 66.4\% to 68.9\%, demonstrating that RL on the original
training tasks can strengthen rather than compromise generalization.

\textbf{Robustness of tool-free RUAs.}
The breakdown across perturbation dimensions reveals complementary
strengths of tool-free and tool-augmented RUAs.
Tool-free RUAs consistently outperform their tool-augmented
counterparts under camera viewpoint, sensor noise, and language
perturbations. The performance gap is particularly pronounced
under sensor noise, where \usrl outperforms both tool-augmented
baselines by more than 20 percentage points.
These findings suggest that internalizing perception and reasoning
within a single VLM can improve robustness to visual and linguistic
variations, whereas external perception tools may introduce
additional sources of error.

\textbf{Sensitivity to robot initial-state perturbations.}
Despite their overall robustness, tool-free RUAs remain more
sensitive to changes in initial robot poses than tool-augmented
RUAs. A possible explanation is that tool-augmented RUAs leverage
calibrated 3D geometry and motion primitives to plan from arbitrary
robot poses, whereas tool-free RUAs generate incremental actions
directly from visual observations and may rely more heavily on
robot configurations encountered during training.

\FloatBarrier
\subsection{Tool-Augmented vs.\ Tool-Free Robot Use at 4B}
\label{sec:tool-analysis}

A fundamental capability of RUAs is grounding object references
in task instructions to the correct entities in the scene.
Tool-augmented RUAs such as \captainfour~\citep{captain} leverage
specialized perception tools for object localization, verification,
and geometric estimation. Intuitively, such tools should provide
more reliable visual grounding than a single 4B VLM.
We investigate whether this is indeed the case and how the failure
modes differ between tool-augmented and tool-free RUAs.
Specifically, we compare \ussft and \usrl with \captainfour,
which shares the same \qwenbase backbone, and include our
27B tool-free teacher \pear~\citep{pear} as a reference.

We conduct this comparison on the object-reference subset of
\liberopara~\citep{liberopara}, which introduces linguistic variations
to \libero-Goal instructions while keeping the scenes, initial
states, and required manipulations unchanged. These variations
include adding or removing object modifiers (Addition/Deletion)
and replacing object names with alternative references
(Habitual and Contextual). By isolating variations in object
references, this benchmark allows us to examine the ability
of RUAs to generalize beyond familiar object descriptions
and correctly ground them in visual observations.
See \cref{app:tool-analysis} for evaluation details.

\begin{table}[t]
  \centering
  \small
  \caption{\textbf{Success rates (\%) on \liberopara across paraphrase categories.} All three 4B RUAs share the same \qwenbase backbone, with \captainfour
relying on external perception tools.
The evaluation comprises 259 episodes across three categories:
Addition/Deletion (98), Contextual (87), and Habitual (74).
The best results in each column are in \best{bold} and the
second-best results are \second{underlined}.}
  \label{tab:para-tools}
  \setlength{\tabcolsep}{7pt}
  \begin{NiceTabular}{lcccc}[cell-space-limits=2pt]
    \CodeBefore\rowcolor{metabg}{1}\Body
    \toprule
    Model & Addition/deletion & Contextual & Habitual & All \\
    \midrule
    \pear (27B) & \second{64.3} & 55.2 & \second{60.8} & \second{60.2} \\
    \midrule
    \captainfour & 63.3 & 54.0 & \best{62.2} & 59.8 \\
    \ussft & 60.2 & \second{58.6} & 55.4 & 58.3 \\
    \usrl & \best{65.3} & \best{63.2} & \second{60.8} & \best{63.3} \\
    \bottomrule
  \end{NiceTabular}
\end{table}

\begin{figure*}[!htbp]
  \centering
  \includegraphics[width=\textwidth]{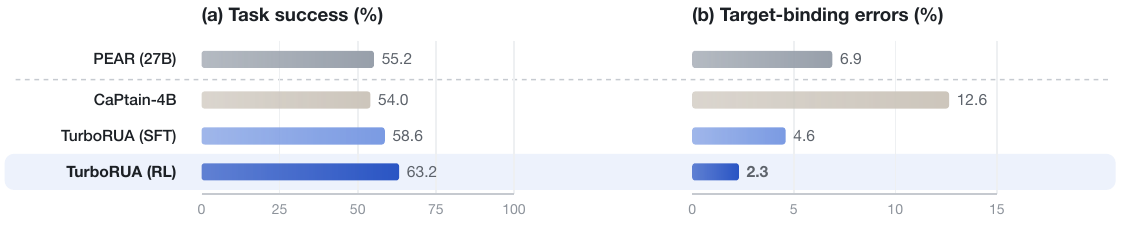}
  \caption{\textbf{Task success and target-binding errors on \liberopara
Contextual paraphrases.}
(a)~Task success rates across different methods.
(b)~Percentage of episodes in which the RUA explicitly commits
to an incorrect object, destination, or object part.
Each RUA is evaluated on 87 Contextual episodes.
See \cref{tab:contextual-binding} for a detailed breakdown of binding
errors and \cref{app:tool-protocol} for the evaluation protocol.}
  \label{fig:tool-quantitative}
\end{figure*}

\textbf{Do perception tools improve target binding?}
\usrl achieves the highest overall success rate on \liberopara
(63.3\%), outperforming both 27B \pear and 4B \captainfour. The advantage is particularly pronounced
on Contextual paraphrases, where objects are referenced indirectly
through their functions or scene context, with \usrl outperforming
\captainfour by 9.2 percentage points.
To further examine target binding, we manually analyze all Contextual
episodes and identify explicit instances where a policy selects or
acts toward an incorrect object or destination
(see \cref{app:tool-annotations} for more details).
Despite access to specialized perception tools, \captainfour
exhibits the highest wrong-binding rate (12.6\%), compared with
only 2.3\% for \usrl (see \cref{fig:tool-quantitative}b).
A similar trend holds when considering only errors that lead to
physical actions toward incorrect targets
(see \cref{tab:contextual-binding}).
These results suggest that external perception tools do not
necessarily improve target binding under ambiguous instructions.

\textbf{Cascading errors in the tool chain.}
Why do specialized perception tools fail to prevent incorrect
target binding? Analysis of all 11 binding errors made by
\captainfour reveals a common pattern of cascading errors across
three stages (see \cref{app:tool-audit}).
(i)~\emph{Error introduction.} In every case, the policy
initiates a \texttt{mark\_point} call with an incorrect pixel
coordinate and a corresponding object label.
(ii)~\emph{Error confirmation.} SAM~3 segments the selected
entity, while Molmo2 verifies its consistency with the label
provided by the policy. Neither tool has access to the original
task instruction, and seven of the 11 erroneous calls return
without any quality warning.
(iii)~\emph{Error propagation.} The selected entity is registered
as a persistent detection handle, which subsequent geometry
and motion tools use to compute and execute robot actions.
Consequently, even when individual tools operate correctly,
an upstream semantic error can be reinforced through local
verification and propagated throughout the tool chain.

\begin{figure*}[!htbp]
  \centering
  \includegraphics[width=\textwidth]{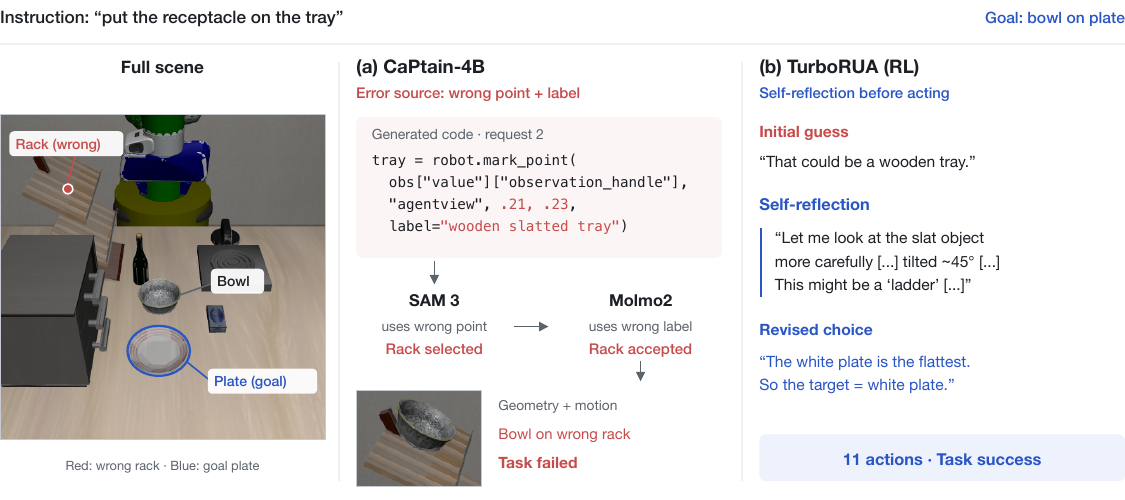}
  \caption{\textbf{Cascading errors in tool-augmented RUAs versus tool-free
self-reflection.}
The full scene shows the target plate and the incorrectly selected rack.
(a)~\captainfour generates an incorrect point and object label in its
tool request. Although the tools operate correctly, they inherit and
propagate these upstream errors, ultimately causing the robot to place
the bowl on the rack.
(b)~\usrl reconsiders its initial prediction, examines the tilted
slats more closely, recognizes the structure as ladder-like, and
correctly identifies the target plate before acting.
The excerpts are taken from its first response ([\ldots] indicates
omitted text), and the subsequent 11 actions successfully complete
the task. See \cref{app:tool-audit,app:rl-revision} for the full analysis.}
  \label{fig:tool-case}
\end{figure*}

\textbf{Case study: incorrect target binding in tool-augmented control.}
Given the instruction \emph{put the receptacle on the tray},
the robot is required to place the metal bowl on the white plate.
However, \captainfour identifies the wooden rack as the destination
and labels it as a \texttt{wooden slatted tray}
(see \cref{fig:tool-case}a).
Both SAM~3 and Molmo2 successfully process the incorrect target
without raising any quality warning.
Subsequent geometry and motion planning inherit this incorrect
binding, ultimately causing the robot to place the bowl on the rack.
The policy continues querying the incorrectly selected structure
until reaching the request limit, without reconsidering the target.
While \ussft also fails due to incorrect target binding,
\usrl successfully completes the task.

\textbf{Self-reflection in \usrl.}
Given the same instruction, \usrl initially considers the wooden
rack as a possible destination but re-examines the visual evidence
before acting. By inspecting the tilted slats more closely, it
recognizes the structure as ladder-like and revisits the task
semantics to correctly identify the white plate as the target
(see \cref{fig:tool-case}b). The agent then successfully completes
the task in 11 actions, illustrating its ability to correct
semantic errors before physical execution.

\FloatBarrier

\subsection{Inference Efficiency}
\label{sec:efficiency}

We benchmark closed-loop inference efficiency on a single consumer
GPU, comparing our 4B RUAs (\ussft and \usrl) with 27B
\pear~\citep{pear} across all four \libero suites under identical
serving conditions. All models use the same mixed-precision
configuration: NVFP4 weights for the MLP and output head,
FP8 weights for attention projections, and an FP8 (E4M3) KV cache.
We use the official quantized checkpoint of \pear and quantize
both \us policies from BF16 to match its configuration, using
calibration trajectories disjoint from the evaluation set.
All models are served using vLLM 0.28.0~\citep{vllm} on a single
RTX 5090 with single-request serving and no speculative decoding.
We measure action latency as the wall-clock time from receiving
an observation to parsing an executable action, and decoding speed
as the number of output tokens generated after the first token
divided by the elapsed time between the first and last tokens.
All reported means are computed with equal weight across episodes.

\begin{table}[t]
  \centering
  \small
  \caption{\textbf{Per-action inference latency on a single RTX 5090.}
All models are evaluated on the full \libero benchmark under
identical mixed-precision deployment settings. Output token counts
and latency are measured per action. The last column reports
the speedup in mean latency relative to \pear.
The best results are in \best{bold} and the second-best results
are \second{underlined}.}
  \label{tab:efficiency}
  \begin{NiceTabular}{lccccccc}[cell-space-limits=2pt]
    \CodeBefore
    \rowcolor{metabg}{1-2}
    \Body
    \toprule
    \Block{2-1}{Model} & Success & Output & Decoding & \Block{1-3}{Latency per action (s) $\downarrow$} & & & \Block{2-1}{Speedup $\uparrow$} \\
    \cmidrule(lr){5-7}
    & (\%) $\uparrow$ & tokens & (tokens/s) $\uparrow$ & Mean & P50 & P95 & \\
    \midrule
    \pear (27B) & \second{74.4} & 2,069 & 70.2 & 31.02 & 11.23 & 136.11 & 1.0$\times$ \\
    \ussft & 72.3 & 2,990 & \best{281.5} & \second{11.79} & \second{3.37} & \second{48.45} & \second{2.6$\times$} \\
    \usrl & \best{74.7} & 2,174 & \second{276.8} & \best{8.62} & \best{3.30} & \best{31.05} & \best{3.6$\bm{\times}$} \\
    \bottomrule
  \end{NiceTabular}
\end{table}

\begin{figure*}[t]
  \centering
  \includegraphics[width=\textwidth]{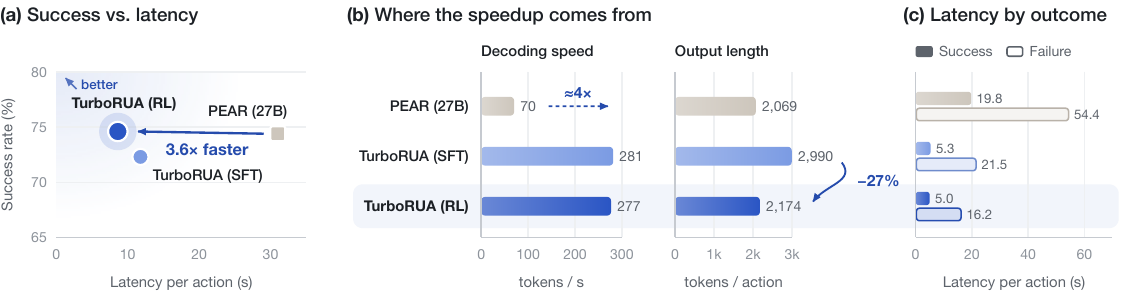}
  \caption{\textbf{Inference efficiency on a single RTX 5090.}
We compare 27B \pear and our 4B \us after SFT and RL under
identical mixed-precision deployment settings.
(a)~Task success rate versus mean latency per action, showing
that \us achieves a substantially better trade-off between
performance and latency.
(b)~Decomposition of inference latency into decoding speed
and output tokens per action, highlighting our additional
efficiency gains from shorter reasoning traces.
(c)~Mean latency per action grouped by task outcome, showing
that failed episodes tend to incur substantially higher latency
than successful ones.}
  \label{fig:efficiency}
\end{figure*}

\textbf{Improved latency and performance trade-off.}
\Cref{tab:efficiency} and \cref{fig:efficiency}a summarize
the inference efficiency results. Compared with 27B \pear,
\usrl reduces mean per-action latency from 31.02\,s to 8.62\,s,
achieving a 3.6$\times$ speedup while slightly improving task
success (74.7\% vs.\ 74.4\%). The improvement is even more
pronounced in tail latency, with the 95th percentile decreasing
from 136.11\,s to 31.05\,s.

\textbf{Sources of the speedup.}
As shown in \cref{fig:efficiency}b, the speedup stems from two
complementary factors: higher decoding throughput and shorter
reasoning traces. Scaling down from 27B to 4B increases decoding
throughput by nearly 4$\times$. However, \ussft generates
substantially longer reasoning traces than \pear, limiting its
overall speedup to 2.6$\times$. Online RL further reduces output
length by 27\% at comparable decoding throughput, bringing
per-action latency from 11.79\,s to 8.62\,s. These results
highlight the importance of improving reasoning efficiency
beyond model downsizing.

\textbf{Latency across successful and failed episodes.}
Across all three models, actions in failed episodes take
approximately 2.8 to 4.0$\times$ longer than those in successful
episodes (see \cref{fig:efficiency}c). While RL only slightly reduces
latency in successful episodes, it substantially reduces latency
in failed episodes from 21.48\,s to 16.16\,s. This suggests that
our RL approach effectively mitigates excessive reasoning in
challenging episodes, improving both average and tail latency.

\FloatBarrier
\subsection{Ablation Study}
\label{sec:ablation}

To examine how different SFT data sources contribute to robot-use
capabilities and generalization, we conduct an ablation study on
\libero and \liberoplus.

\begin{table}[t]
  \centering
  \footnotesize
  \caption{\textbf{Ablation of SFT data sources on \libero and \liberoplus
(success rate, \%).}
Starting from 27B teacher trajectories, we progressively incorporate
reasoning-annotated expert trajectories derived from \libero
demonstrations, expert trajectories collected from pretrained robot
policies, and successful rollouts from the intermediate 4B student.
All configurations are evaluated on the 160-episode \libero subset
and the 280-episode \liberoplus subset.
The best results in each column are in \best{bold} and the second-best
results are \second{underlined}, with ties sharing the same rank.}
  \label{tab:sft-ablation}
  \setlength{\tabcolsep}{1.85pt}
  \begin{NiceTabular}{@{\hspace{2.0pt}}lccccc@{\hspace{7pt}}cccccccc@{\hspace{2.0pt}}}[cell-space-limits=2pt]
    \CodeBefore
    \rowcolor{metabg}{1-2}
    \Body
    \toprule
    \Block{2-1}{SFT Data} & \Block{1-5}{\libero (\%) $\uparrow$} & & & & & \Block{1-8}{\liberoplus (\%) $\uparrow$} & & & & & & & \\
    \cmidrule(lr){2-6}\cmidrule(lr){7-14}
    & Spatial & Object & Goal & Long & Avg. & Camera & Robot & Language & Light & Background & Noise & Layout & All \\
    \midrule
    Teacher only & \best{90.0} & 80.0 & \best{67.5} & \best{47.5} & 71.3 & 65.0 & 32.5 & \second{65.0} & \second{72.5} & \best{75.0} & \second{65.0} & \second{65.0} & \second{62.9} \\
    + Expert demonstrations & 85.0 & \best{95.0} & \second{65.0} & 42.5 & 71.9 & \second{72.5} & 35.0 & 62.5 & 62.5 & 67.5 & 60.0 & \best{67.5} & 61.1 \\
    + Robot policy rollouts & \second{87.5} & 90.0 & \second{65.0} & \best{47.5} & \second{72.5} & 70.0 & \best{40.0} & 62.5 & 65.0 & \second{70.0} & 57.5 & 57.5 & 60.4 \\
    \midrule
    + Student (Our method) & 85.0 & \best{95.0} & \second{65.0} & \best{47.5} & \best{73.1} & \best{77.5} & \best{40.0} & \best{70.0} & \best{75.0} & \second{70.0} & \best{67.5} & \second{65.0} & \best{66.4} \\
    \bottomrule
  \end{NiceTabular}
\end{table}

\textbf{Limitations of teacher and expert trajectories.}
Distilling solely from teacher trajectories yields an average
success rate of 71.3\% on \libero and 62.9\% on \liberoplus,
highlighting the limitations of relying on a single teacher
distribution. Incorporating expert trajectories from \libero
demonstrations and pretrained robot policies improves
in-distribution performance to 72.5\%, but reduces generalization
performance to 60.4\%. This observation is consistent with our
analysis in \cref{sec:method:distillation,app:student-analysis}:
reasoning annotations generated retrospectively from given expert
actions tend to lack exploratory verification and self-correction
(see \cref{tab:student-case}). Directly learning from these annotations
may therefore introduce a distribution gap that compromises
generalization despite improved task coverage.

\textbf{Importance of student trajectories.}
Incorporating student trajectories bridges the gap between
broader task coverage and interactive reasoning. By learning
from both teacher and expert trajectories and subsequently
interacting with the environment, the intermediate student
generates reasoning traces that reflect its own decision-making
process. Adding these trajectories improves performance on both
\libero and \liberoplus, with a particularly substantial gain
on \liberoplus from 60.4\% to 66.4\%.
These results highlight the complementary roles of the three
data sources: teacher trajectories provide foundational robot-use
capabilities, expert trajectories broaden task coverage, and
student trajectories help translate the acquired capabilities
into generalizable closed-loop control.
\FloatBarrier
\section{Conclusion}
\label{sec:conclusion}

We presented \us, demonstrating that effective tool-free robot use
does not necessarily require large reasoning models or extensive
RL training. Through diverse trajectory distillation, targeted RL,
and test-time context management, our 4B model establishes
state-of-the-art performance among 4B RUAs, surpassing both
tool-free and tool-augmented approaches. It also slightly
outperforms 27B \pear while achieving 3.6$\times$ faster inference,
stronger generalization to unseen conditions, and substantially
lower training compute. Our analysis further highlights the
benefits of internalizing embodied capabilities within a single
VLM, particularly in enabling self-correction and mitigating
cascading errors associated with external tool use.
Together, these findings demonstrate that compact tool-free RUAs
can think faster and act better, offering a promising path toward
efficient, practical, and generalizable robot use.

\section{Limitations}
\label{sec:limitations}

\textbf{Real-robot evaluation.}
Our training and evaluation are conducted entirely in simulation
using the \libero benchmark family. Although prior work~\citep{pear}
has demonstrated zero-shot transfer of tool-free RUAs to physical
robots, validating \us on real hardware remains important future
work.

\textbf{Inference latency.}
Despite achieving a 3.6$\times$ inference speedup over 27B \pear,
\us still requires several seconds to generate each action,
limiting its applicability to tasks requiring high-frequency
control. Further improving reasoning efficiency through reasoning
compression, adaptive reasoning budgets, and speculative decoding
represents a promising direction.

\textbf{Long-horizon reasoning and spatial generalization.}
Despite the overall strong performance of \us, long-horizon tasks
remain challenging for smaller VLMs. Moreover, tool-free RUAs
are particularly sensitive to unseen initial robot configurations,
where tool-augmented approaches benefit from calibrated 3D geometry
and motion primitives. Training with more diverse initial robot
configurations and explicitly adapting models to compacted
interaction histories may help address these limitations.

\IfFileExists{paper.bib}{%
  \bibliographystyle{assets/plainnat}
  \bibliography{paper}

\begin{thebibliography}{63}
\providecommand{\natexlab}[1]{#1}
\providecommand{\url}[1]{\texttt{#1}}
\expandafter\ifx\csname urlstyle\endcsname\relax
  \providecommand{\doi}[1]{doi: #1}\else
  \providecommand{\doi}{doi: \begingroup \urlstyle{rm}\Url}\fi

\bibitem[{Anthropic}(2026)]{anthropic2026fable}
{Anthropic}.
\newblock Introducing {Claude Fable 5.2} and {Claude Mythos 5.2}.
\newblock \url{https://www.anthropic.com/claude-fable-and-mythos-5-2}, 2026.

\bibitem[Arora and Zanette(2026)]{arora2026training}
Daman Arora and Andrea Zanette.
\newblock Training language models to reason efficiently.
\newblock \emph{Advances in Neural Information Processing Systems},
  38:\penalty0 60770--60808, 2026.

\bibitem[Black et~al.(2024)Black, Brown, Driess, Esmail, Equi, Finn, Fusai,
  Groom, Hausman, Ichter, et~al.]{pi0}
Kevin Black, Noah Brown, Danny Driess, Adnan Esmail, Michael Equi, Chelsea
  Finn, Niccolo Fusai, Lachy Groom, Karol Hausman, Brian Ichter, et~al.
\newblock $\pi_0$: A vision-language-action flow model for general robot
  control.
\newblock \emph{arXiv preprint arXiv:2410.24164}, 2024.

\bibitem[Brohan et~al.(2023)Brohan, Brown, Carbajal, Chebotar, Chen,
  Choromanski, Ding, Driess, Dubey, Finn, et~al.]{rt2}
Anthony Brohan, Noah Brown, Justice Carbajal, Yevgen Chebotar, Xi~Chen,
  Krzysztof Choromanski, Tianli Ding, Danny Driess, Avinava Dubey, Chelsea
  Finn, et~al.
\newblock {RT-2}: Vision-language-action models transfer web knowledge to
  robotic control.
\newblock \emph{arXiv preprint arXiv:2307.15818}, 2023.

\bibitem[Carion et~al.(2025)Carion, Gustafson, Hu, Debnath, Hu, Suris, Ryali,
  Alwala, Khedr, Huang, et~al.]{sam3}
Nicolas Carion, Laura Gustafson, Yuan-Ting Hu, Shoubhik Debnath, Ronghang Hu,
  Didac Suris, Chaitanya Ryali, Kalyan~Vasudev Alwala, Haitham Khedr, Andrew
  Huang, et~al.
\newblock {SAM} 3: Segment anything with concepts.
\newblock \emph{arXiv preprint arXiv:2511.16719}, 2025.

\bibitem[Chen et~al.(2016)Chen, Xu, Zhang, and Guestrin]{chen2016training}
Tianqi Chen, Bing Xu, Chiyuan Zhang, and Carlos Guestrin.
\newblock Training deep nets with sublinear memory cost.
\newblock \emph{arXiv preprint arXiv:1604.06174}, 2016.

\bibitem[Chu et~al.(2026)Chu, Barr, Goues, O'Hearn, Harman, Sarro, and
  Ye]{openrua}
Zhaoyang Chu, Earl~T. Barr, Claire~Le Goues, Peter O'Hearn, Mark Harman,
  Federica Sarro, and He~Ye.
\newblock {OpenRUA}: Robot-use agents are zero-shot visuomotor policies.
\newblock \emph{arXiv preprint arXiv:2610.02459}, 2026.

\bibitem[Clark et~al.(2026)Clark, Zhang, Ma, Park, Salehi, Tripathi, Lee, Ren,
  Kim, Yang, et~al.]{molmo2}
Christopher Clark, Jieyu Zhang, Zixian Ma, Jae~Sung Park, Mohammadreza Salehi,
  Rohun Tripathi, Sangho Lee, Zhongzheng Ren, Chris~Dongjoo Kim, Yinuo Yang,
  et~al.
\newblock {Molmo2}: Open weights and data for vision-language models with video
  understanding and grounding.
\newblock \emph{arXiv preprint arXiv:2601.10611}, 2026.

\bibitem[Dai et~al.(2026)Dai, Liu, Chen, Liu, Ding, and Huang]{embodyagent}
Wei Dai, Jinkun Liu, Jiayi Chen, Han Liu, Wenbo Ding, and Shaolun Huang.
\newblock {EmbodyAgent}: Post-training embodied {VLM} agents via distillation,
  {SFT}, and {RL}.
\newblock \emph{arXiv preprint arXiv:2611.26196}, 2026.

\bibitem[Fan et~al.(2026)Fan, He, Jiang, Wu, Wang, and Yue]{captain}
Yijia Fan, Xilin He, Yilei Jiang, Dongming Wu, Jiaxu Wang, and Xiangyu Yue.
\newblock {CaPtain}: Post-training open robot-use agents with a physics critic.
\newblock \emph{arXiv preprint arXiv:2610.40799}, 2026.

\bibitem[Fei et~al.(2025)Fei, Wang, Shi, Dai, Cai, Qian, Ji, He, Zhang, Fei,
  Fu, Gong, and Qiu]{liberoplus}
Senyu Fei, Siyin Wang, Junhao Shi, Zihao Dai, Jikun Cai, Pengfang Qian, Li~Ji,
  Xinzhe He, Shiduo Zhang, Zhaoye Fei, Jinlan Fu, Jingjing Gong, and Xipeng
  Qiu.
\newblock {LIBERO-Plus}: In-depth robustness analysis of vision-language-action
  models.
\newblock \emph{arXiv preprint arXiv:2510.13626}, 2025.

\bibitem[Fu et~al.(2026)Fu, Yu, El-Refai, Kou, Xue, Huang, Xiao, Fei-Fei, Shi,
  Wu, Sastry, Zhu, Goldberg, and Fan]{capx}
Letian Fu, Justin Yu, Karim El-Refai, Ethan Kou, Haoru Xue, Huang Huang, Wenli
  Xiao, Li~Fei-Fei, Guanya Shi, Jiajun Wu, S.~Shankar Sastry, Yuke Zhu, Ken
  Goldberg, and Linxi Fan.
\newblock {CaP-X}: A framework for benchmarking and improving coding agents for
  robot manipulation.
\newblock In \emph{International Conference on Machine Learning (ICML)}, 2026.

\bibitem[{Galbot Team} et~al.(2026){Galbot Team}, Chen, Cheng, Deng, Ding,
  Dong, Gao, Jia, Li, Li, et~al.]{galbot2026astra}
{Galbot Team}, Xuchuan Chen, Xiaoqian Cheng, Yu~Deng, Lihe Ding, Shaocong Dong,
  Xiangjun Gao, Haozhe Jia, Zekai Li, Zhoujian Li, et~al.
\newblock Systematically exploring the capabilities of {GPT-6 Astra} as
  embodied policies.
\newblock \emph{arXiv preprint arXiv:2609.38537}, 2026.

\bibitem[Gong et~al.(2026)Gong, Zheng, Hou, Lee, Guo, Tan, Wen, Wang, He,
  Zhang, and Mi]{tinyastral}
Kehong Gong, Xiaoxu Zheng, Guanli Hou, Seunghun Lee, Mengqi Guo, Runjia Tan,
  Zhengyu Wen, Qi~Wang, Xiaoyu He, Mingyuan Zhang, and Michael~Bi Mi.
\newblock {TinyAstral}: Transferring self-evolving harnesses to tiny generalist
  manipulation agents.
\newblock \emph{arXiv preprint arXiv:2610.41216}, 2026.

\bibitem[Guo et~al.(2026)Guo, Yan, Zhong, Ban, Gao, Ji, Liu, Liu, Lu, Ma, Shi,
  Yang, Yuan, Zhou, Zhu, Li, and Chen]{guo2026fastrua}
Yanjiang Guo, Haodong Yan, Zhide Zhong, Tun Ban, Jingyue Gao, Xiang Ji, Chenxin
  Liu, Yichen Liu, Qingzhou Lu, Yibo Ma, Chengming Shi, Qingyuan Yang, Puzhen
  Yuan, Shunkai Zhou, Xiang Zhu, Haoang Li, and Jianyu Chen.
\newblock {Fast-RUA}: Post-training a real-time robot-use agent.
\newblock \emph{arXiv preprint arXiv:2612.06021}, 2026.

\bibitem[Isola(2026)]{isola2026rua}
Phillip Isola.
\newblock Robot-use agents.
\newblock \url{https://web.mit.edu/phillipi/www/writing/robot-use-agents.html},
  2026.

\bibitem[Jacobs et~al.(2023)Jacobs, Tanaka, Zhang, Zhang, Song, Rajbhandari,
  and He]{jacobs2023deepspeed}
Sam~Ade Jacobs, Masahiro Tanaka, Chengming Zhang, Minjia Zhang, Shuaiwen~Leon
  Song, Samyam Rajbhandari, and Yuxiong He.
\newblock Deepspeed ulysses: System optimizations for enabling training of
  extreme long sequence transformer models.
\newblock \emph{arXiv preprint arXiv:2309.14509}, 2023.

\bibitem[Kalashnikov et~al.(2018)Kalashnikov, Irpan, Pastor, Ibarz, Herzog,
  Jang, Quillen, Holly, Kalakrishnan, Vanhoucke,
  et~al.]{kalashnikov2018scalable}
Dmitry Kalashnikov, Alex Irpan, Peter Pastor, Julian Ibarz, Alexander Herzog,
  Eric Jang, Deirdre Quillen, Ethan Holly, Mrinal Kalakrishnan, Vincent
  Vanhoucke, et~al.
\newblock Scalable deep reinforcement learning for vision-based robotic
  manipulation.
\newblock In \emph{Conference on robot learning}, pages 651--673. PMLR, 2018.

\bibitem[Kim et~al.(2026{\natexlab{a}})Kim, Kim, Kang, Kim, and
  Jung]{liberopara}
Chanyoung Kim, Minwoo Kim, Minseok Kang, Hyunwoo Kim, and Dahuin Jung.
\newblock {LIBERO-Para}: A diagnostic benchmark and metrics for paraphrase
  robustness in {VLA} models.
\newblock \emph{arXiv preprint arXiv:2603.28301}, 2026{\natexlab{a}}.
\newblock Version 3.

\bibitem[Kim et~al.(2024)Kim, Pertsch, Karamcheti, Xiao, Balakrishna, Nair,
  Rafailov, Foster, Lam, Sanketi, et~al.]{openvla}
Moo~Jin Kim, Karl Pertsch, Siddharth Karamcheti, Ted Xiao, Ashwin Balakrishna,
  Suraj Nair, Rafael Rafailov, Ethan Foster, Grace Lam, Pannag Sanketi, et~al.
\newblock {OpenVLA}: An open-source vision-language-action model.
\newblock \emph{arXiv preprint arXiv:2406.09246}, 2024.

\bibitem[Kim et~al.(2025)Kim, Finn, and Liang]{openvlaoft}
Moo~Jin Kim, Chelsea Finn, and Percy Liang.
\newblock Fine-tuning vision-language-action models: Optimizing speed and
  success.
\newblock \emph{arXiv preprint arXiv:2502.19645}, 2025.

\bibitem[Kim et~al.(2026{\natexlab{b}})Kim, Gao, Lin, Lin, Ge, Lam, Liang,
  Song, Liu, Finn, and Gu]{cosmospolicy}
Moo~Jin Kim, Yihuai Gao, Tsung-Yi Lin, Yen-Chen Lin, Yunhao Ge, Grace Lam,
  Percy Liang, Shuran Song, Ming-Yu Liu, Chelsea Finn, and Jinwei Gu.
\newblock {Cosmos Policy}: Fine-tuning video models for visuomotor control and
  planning.
\newblock In \emph{International Conference on Learning Representations
  (ICLR)}, 2026{\natexlab{b}}.

\bibitem[{Kimi Team} et~al.(2025){Kimi Team}, Du, Gao, Xing, Jiang, Chen, Li,
  Xiao, Du, Liao, et~al.]{kimik15}
{Kimi Team}, Angang Du, Bofei Gao, Bowei Xing, Changjiu Jiang, Cheng Chen,
  Cheng Li, Chenjun Xiao, Chenzhuang Du, Chonghua Liao, et~al.
\newblock {Kimi k1.5}: Scaling reinforcement learning with {LLMs}.
\newblock \emph{arXiv preprint arXiv:2501.12599}, 2025.

\bibitem[Kwon et~al.(2023)Kwon, Li, Zhuang, Sheng, Zheng, Yu, Gonzalez, Zhang,
  and Stoica]{vllm}
Woosuk Kwon, Zhuohan Li, Siyuan Zhuang, Ying Sheng, Lianmin Zheng, Cody~Hao Yu,
  Joseph Gonzalez, Hao Zhang, and Ion Stoica.
\newblock Efficient memory management for large language model serving with
  {PagedAttention}.
\newblock In \emph{Proceedings of the 29th Symposium on Operating Systems
  Principles (SOSP)}, pages 611--626, 2023.
\newblock \doi{10.1145/3600006.3613165}.

\bibitem[Li et~al.(2026{\natexlab{a}})Li, Xiang, Cheng, Qiao, Zhu, Hou, Li,
  Zeng, Huang, Zhao, Wang, Li, Liu, Yang, Zhao, and Chen]{neso}
Kehan Li, Kun Xiang, Zesen Cheng, Pengchong Qiao, Minghao Zhu, Bohan Hou, Xin
  Li, Minghua Zeng, Siteng Huang, Yaxi Zhao, Xu~Wang, Siheng Li, Chengju Liu,
  Jianfei Yang, Deli Zhao, and Mingxiu Chen.
\newblock Neso: Unlocking robot-use capability in {LLMs} efficiently via
  reinforcement learning.
\newblock \emph{arXiv preprint arXiv:2612.02557}, 2026{\natexlab{a}}.

\bibitem[Li et~al.(2026{\natexlab{b}})Li, Liu, Li, Zhao, Shi, Zhao, Zhang,
  Tian, Zhong, Chen, and Shen]{roboharnessrl}
Liyang Li, Mingyu Liu, Xiaoman Li, Zhiyue Zhao, Jin-Chuan Shi, Canyu Zhao,
  Haokai Zhang, Jinyuan Tian, Linhao Zhong, Hao Chen, and Chunhua Shen.
\newblock {RoboHarness-RL}: Agentic reinforcement learning for {VLM}-based
  robot manipulation.
\newblock \emph{arXiv preprint arXiv:2611.32016}, 2026{\natexlab{b}}.

\bibitem[Li et~al.(2025{\natexlab{a}})Li, Gao, Sadigh, and Song]{uva}
Shuang Li, Yihuai Gao, Dorsa Sadigh, and Shuran Song.
\newblock Unified video action model.
\newblock In \emph{Robotics: Science and Systems (RSS)}, 2025{\natexlab{a}}.
\newblock \doi{10.15607/RSS.2025.XXI.074}.

\bibitem[Li et~al.(2026{\natexlab{c}})Li, Zhou, Li, Li, Zhang, Lai, Zhang, and
  Wang]{solve}
Xiang Li, Hongyu Zhou, Ya-Li Li, Tao Li, Rui Zhang, Junjie Lai, Weihua Zhang,
  and Shengjin Wang.
\newblock {SOLVE}: Sparse, ordered keyposes make {LLM} agents versatile and
  efficient robot manipulator.
\newblock \emph{arXiv preprint arXiv:2611.34750}, 2026{\natexlab{c}}.

\bibitem[Li et~al.(2025{\natexlab{b}})Li, Yue, Xu, Jiang, Niu, Lin,
  Ramasubramanian, and Poovendran]{cotanalysis_li2025}
Yuetai Li, Xiang Yue, Zhangchen Xu, Fengqing Jiang, Luyao Niu, Bill~Yuchen Lin,
  Bhaskar Ramasubramanian, and Radha Poovendran.
\newblock {Small Models Struggle to Learn from Strong Reasoners}.
\newblock In \emph{Findings of the Association for Computational Linguistics:
  ACL 2025}, 2025{\natexlab{b}}.
\newblock \url{https://aclanthology.org/2025.findings-acl.1301/}.

\bibitem[Li et~al.(2026{\natexlab{d}})Li, Zhang, Li, Huang, Wang, Zhang, Deng,
  Wei, Zhang, Gao, et~al.]{robok1}
Zexi Li, Yehang Zhang, Wenqian Li, Haojian Huang, Chenxu Wang, Chunyang Zhang,
  Shiyuan Deng, Yangkai Wei, Tianyi Zhang, Ruize Gao, et~al.
\newblock {Robo-Harness K1}: Harnessing robot-use agents via perception
  augmentation.
\newblock \emph{arXiv preprint arXiv:2609.29389}, 2026{\natexlab{d}}.

\bibitem[Liang et~al.(2023)Liang, Huang, Xia, Xu, Hausman, Ichter, Florence,
  and Zeng]{cap}
Jacky Liang, Wenlong Huang, Fei Xia, Peng Xu, Karol Hausman, Brian Ichter, Pete
  Florence, and Andy Zeng.
\newblock Code as policies: Language model programs for embodied control.
\newblock In \emph{IEEE International Conference on Robotics and Automation
  (ICRA)}, pages 9493--9500, 2023.
\newblock \doi{10.1109/ICRA48891.2023.10160591}.

\bibitem[Liu et~al.(2023)Liu, Zhu, Gao, Feng, Liu, Zhu, and Stone]{libero}
Bo~Liu, Yifeng Zhu, Chongkai Gao, Yihao Feng, Qiang Liu, Yuke Zhu, and Peter
  Stone.
\newblock {LIBERO}: Benchmarking knowledge transfer for lifelong robot
  learning.
\newblock \emph{arXiv preprint arXiv:2306.03310}, 2023.

\bibitem[Liu et~al.(2026{\natexlab{a}})Liu, Shen, Cheng, Mi, Tang, Liu, Xiang,
  Li, Li, and Tang]{liu2026roboicl}
Fangcheng Liu, Yeqing Shen, Anda Cheng, Weishi Mi, Chao Tang, Chenyuan Liu,
  Yushun Xiang, Tingguang Li, Yong-Lu Li, and Yehui Tang.
\newblock {RoboICL}: Embodied in-context learning with {GPT-6 Astra}.
\newblock \emph{arXiv preprint arXiv:2609.34261}, 2026{\natexlab{a}}.

\bibitem[Liu et~al.(2026{\natexlab{b}})Liu, Li, Yao, Shi, Zhou, Huang, Huang,
  and Mao]{guava}
Haowen Liu, Xirui Li, Shaoxiong Yao, Peng Shi, Tianyi Zhou, Jia-Bin Huang,
  Furong Huang, and Jiayuan Mao.
\newblock Guava: Distilling frontier {VLMs} into a compact agent through a
  robotic manipulation harness.
\newblock \emph{arXiv preprint arXiv:2606.18363}, 2026{\natexlab{b}}.

\bibitem[Liu et~al.(2026{\natexlab{c}})Liu, Dao, Bao, Ahmed, Xu, Li, Chen, and
  Shang]{robomopd}
Xinxin Liu, Anh Dao, Wenrui Bao, Rafid Ahmed, Bingxin Xu, Ming Li, Chen Chen,
  and Yuzhang Shang.
\newblock Generalizing agentic robotics via multi-teacher on-policy
  distillation.
\newblock \emph{arXiv preprint arXiv:2611.30997}, 2026{\natexlab{c}}.

\bibitem[Liu et~al.(2026{\natexlab{d}})Liu, Xu, Bao, Li, Bao, Chen, and
  Shang]{agenticroborl}
Xinxin Liu, Bingxin Xu, Wenrui Bao, Ming Li, Wentao Bao, Chen Chen, and Yuzhang
  Shang.
\newblock {AgenticRoboRL}: Bringing coding-agent post-training to agentic
  robotics.
\newblock \emph{arXiv preprint arXiv:2610.28589}, 2026{\natexlab{d}}.

\bibitem[Liu et~al.(2025)Liu, Chen, Li, Qi, Pang, Du, Lee, and Lin]{drgrpo}
Zichen Liu, Changyu Chen, Wenjun Li, Penghui Qi, Tianyu Pang, Chao Du, Wee~Sun
  Lee, and Min Lin.
\newblock Understanding {R1-Zero}-like training: A critical perspective.
\newblock \emph{arXiv preprint arXiv:2503.20783}, 2025.

\bibitem[Lu et~al.(2026)Lu, Wu, Kou, Lin, Fu, Xiao, Mandlekar, Xu, Shi,
  Goldberg, Chen, Chowdhury, Kautz, Zhu, Fan, and Wang]{aspire}
Runyu Lu, Yubo Wu, Ethan Kou, Haotian Lin, Letian Fu, Wenli Xiao, Ajay
  Mandlekar, Yinzhen Xu, Guanya Shi, Ken Goldberg, Ang Chen, Mosharaf
  Chowdhury, Jan Kautz, Yuke Zhu, Linxi Fan, and Guanzhi Wang.
\newblock {ASPIRE}: Agentic /skills discovery for robotics.
\newblock \emph{arXiv preprint arXiv:2607.00272}, 2026.

\bibitem[Ma et~al.(2022)Ma, Sodhani, Jayaraman, Bastani, Kumar, and
  Zhang]{ma2022vip}
Yecheng~Jason Ma, Shagun Sodhani, Dinesh Jayaraman, Osbert Bastani, Vikash
  Kumar, and Amy Zhang.
\newblock Vip: Towards universal visual reward and representation via
  value-implicit pre-training.
\newblock \emph{arXiv preprint arXiv:2210.00030}, 2022.

\bibitem[Marek and Ryabinin(2026)]{scorecentering}
Martin Marek and Max Ryabinin.
\newblock Score centering stabilizes off-policy reinforcement learning.
\newblock \emph{arXiv preprint arXiv:2609.20807}, 2026.

\bibitem[{NVIDIA} et~al.(2025){NVIDIA}, Bjorck, Casta{\~n}eda, Cherniadev, Da,
  Ding, Fan, Fang, Fox, Hu, et~al.]{gr00tn1}
{NVIDIA}, Johan Bjorck, Fernando Casta{\~n}eda, Nikita Cherniadev, Xingye Da,
  Runyu Ding, Linxi Fan, Yu~Fang, Dieter Fox, Fengyuan Hu, et~al.
\newblock {GR00T N1}: An open foundation model for generalist humanoid robots.
\newblock \emph{arXiv preprint arXiv:2503.14734}, 2025.

\bibitem[{OpenAI}(2026{\natexlab{a}})]{gpt61sol}
{OpenAI}.
\newblock Introducing {GPT-6.1 Sol}.
\newblock \url{https://openai.com/index/introducing-gpt-6-1-sol/},
  2026{\natexlab{a}}.

\bibitem[{OpenAI}(2026{\natexlab{b}})]{gpt6astra}
{OpenAI}.
\newblock {GPT-6 Astra}: A new generation of intelligence.
\newblock \url{https://openai.com/index/gpt-6-astra/}, 2026{\natexlab{b}}.

\bibitem[{ORA Team}(2026)]{ora2026}
{ORA Team}.
\newblock {ORA}: Open robot-use agents.
\newblock \url{https://haoailab.com/blogs/ora/}, 2026.
\newblock Hao AI Lab, UC San Diego.

\bibitem[{Physical Intelligence} et~al.(2025){Physical Intelligence}, Black,
  Brown, Darpinian, Dhabalia, Driess, Esmail, Equi, Finn, Fusai, et~al.]{pi05}
{Physical Intelligence}, Kevin Black, Noah Brown, James Darpinian, Karan
  Dhabalia, Danny Driess, Adnan Esmail, Michael Equi, Chelsea Finn, Niccolo
  Fusai, et~al.
\newblock $\pi_{0.5}$: a vision-language-action model with open-world
  generalization.
\newblock \emph{arXiv preprint arXiv:2504.16054}, 2025.

\bibitem[{Qwen Team}(2026{\natexlab{a}})]{qwen3.5}
{Qwen Team}.
\newblock {Qwen3.5}: Towards native multimodal agents, February
  2026{\natexlab{a}}.
\newblock \url{https://qwen.ai/blog?id=qwen3.5}.

\bibitem[{Qwen Team}(2026{\natexlab{b}})]{qwen38}
{Qwen Team}.
\newblock {Qwen3.8-27B}.
\newblock \url{https://huggingface.co/Qwen/Qwen3.8-27B}, 2026{\natexlab{b}}.

\bibitem[Rajbhandari et~al.(2020)Rajbhandari, Rasley, Ruwase, and
  He]{rajbhandari2020zero}
Samyam Rajbhandari, Jeff Rasley, Olatunji Ruwase, and Yuxiong He.
\newblock Zero: Memory optimizations toward training trillion parameter models.
\newblock In \emph{SC20: international conference for high performance
  computing, networking, storage and analysis}, pages 1--16. IEEE, 2020.

\bibitem[Shao et~al.(2024)Shao, Wang, Zhu, Xu, Song, Bi, Zhang, Zhang, Li, Wu,
  and Guo]{deepseekmath}
Zhihong Shao, Peiyi Wang, Qihao Zhu, Runxin Xu, Junxiao Song, Xiao Bi, Haowei
  Zhang, Mingchuan Zhang, Y.~K. Li, Y.~Wu, and Daya Guo.
\newblock {DeepSeekMath}: Pushing the limits of mathematical reasoning in open
  language models.
\newblock \emph{arXiv preprint arXiv:2402.03300}, 2024.

\bibitem[Si et~al.(2026)Si, Bi, Yang, Ni, Huang, Wang, Jiang, Zhang, Ruan,
  Zhang, Wang, Li, Feng, Dong, and Zhou]{pyrualean}
Ruiyang Si, Jianxin Bi, Shunyu Yang, Rui Ni, Wenbo Huang, Qiang Wang, Shulong
  Jiang, Yintianrun Zhang, Feixiang Ruan, Kewei Zhang, Duomin Wang, Xiuyu Li,
  Haiwen Feng, Zhen Dong, and Daquan Zhou.
\newblock Fewer tokens, better action: {GPT-6 Astra} robot agents with 14\%
  higher success rate but 65\% fewer tokens.
\newblock \emph{arXiv preprint arXiv:2610.01939}, 2026.

\bibitem[Tang et~al.(2026)Tang, Zhang, Guo, Zhao, Zhao, Li, Li, Zhao, Bian,
  Liu, and Han]{pear}
Jiaming Tang, Zhuoyang Zhang, Junxian Guo, Fangzhou Zhao, Yilong Zhao, Zekai
  Li, Xingyang Li, Yuyang Zhao, Song Bian, Zhijian Liu, and Song Han.
\newblock Training reasoning models in simulation to natively use real robots.
\newblock \emph{arXiv preprint arXiv:2611.18562}, 2026.

\bibitem[{Team SenseNova} et~al.(2026){Team SenseNova}, {Joint Research Team},
  Cai, Cao, Chen, Chua, Dai, Deng, Deng, Diao, et~al.]{sensenova2026astra}
{Team SenseNova}, {Joint Research Team}, Zhongang Cai, Ziang Cao, Tailai Chen,
  Han~Chong Chua, Linjun Dai, Hanming Deng, Hokin Deng, Haiwen Diao, et~al.
\newblock Has {GPT-6-Astra} achieved embodied intelligence?
\newblock \emph{arXiv preprint arXiv:2610.22471}, 2026.

\bibitem[Turpin et~al.(2023)Turpin, Michael, Perez, and
  Bowman]{cotanalysis_turpin2023}
Miles Turpin, Julian Michael, Ethan Perez, and Samuel~R. Bowman.
\newblock {Language Models Don't Always Say What They Think: Unfaithful
  Explanations in Chain-of-Thought Prompting}.
\newblock In \emph{Advances in Neural Information Processing Systems}, 2023.
\newblock \url{https://arxiv.org/abs/2305.04388}.

\bibitem[Uesato et~al.(2022)Uesato, Kushman, Kumar, Song, Siegel, Wang,
  Creswell, Irving, and Higgins]{uesato2022solving}
Jonathan Uesato, Nate Kushman, Ramana Kumar, Francis Song, Noah Siegel, Lisa
  Wang, Antonia Creswell, Geoffrey Irving, and Irina Higgins.
\newblock Solving math word problems with process-and outcome-based feedback.
\newblock \emph{arXiv preprint arXiv:2211.14275}, 2022.

\bibitem[Xu et~al.(2026)Xu, Bao, Liu, Zhou, Shang, and Ferrara]{chunkact}
Bingxin Xu, Wenrui Bao, Xinxin Liu, Jiawei Zhou, Yuzhang Shang, and Emilio
  Ferrara.
\newblock {ChunkAct}: Action chunking for agentic robotics.
\newblock \emph{arXiv preprint arXiv:2610.18874}, 2026.

\bibitem[Yang et~al.(2026)Yang, Khetan, and Zhang]{yang2026astranomy}
Jenai~Xuning Yang, Ashna Khetan, and Shun Zhang.
\newblock Astranomy: An empirical study of {GPT-6 Astra} as a native robot
  policy.
\newblock \url{https://research.nvidia.com/labs/srl/projects/astranomy/}, 2026.
\newblock CoRL 2026 Late-Breaking Results.

\bibitem[Ye et~al.(2026{\natexlab{a}})Ye, Wang, Ni, Huang, Zhao, Li, Li, Li,
  Lv, Liu, et~al.]{gigaworld}
Angen Ye, Boyuan Wang, Chaojun Ni, Guan Huang, Guosheng Zhao, Hao Li, Hengtao
  Li, Jie Li, Jindi Lv, Jingyu Liu, et~al.
\newblock {GigaWorld-Policy}: An efficient action-centered world--action model.
\newblock \emph{arXiv preprint arXiv:2603.17240}, 2026{\natexlab{a}}.

\bibitem[Ye et~al.(2026{\natexlab{b}})Ye, Ge, Zheng, Gao, Yu, Kurian, Indupuru,
  Tan, Zhu, Xiang, et~al.]{dreamzero}
Seonghyeon Ye, Yunhao Ge, Kaiyuan Zheng, Shenyuan Gao, Sihyun Yu, George
  Kurian, Suneel Indupuru, You~Liang Tan, Chuning Zhu, Jiannan Xiang, et~al.
\newblock World action models are zero-shot policies.
\newblock \emph{arXiv preprint arXiv:2602.15922}, 2026{\natexlab{b}}.

\bibitem[Yu et~al.(2025)Yu, Zhang, Zhu, Yuan, Zuo, Yue, Dai, Fan, Liu, Liu,
  et~al.]{dapo}
Qiying Yu, Zheng Zhang, Ruofei Zhu, Yufeng Yuan, Xiaochen Zuo, Yu~Yue, Weinan
  Dai, Tiantian Fan, Gaohong Liu, Lingjun Liu, et~al.
\newblock {DAPO}: An open-source {LLM} reinforcement learning system at scale.
\newblock \emph{arXiv preprint arXiv:2503.14476}, 2025.

\bibitem[Yuan et~al.(2026)Yuan, Dong, Liu, and Zhao]{fastwam}
Tianyuan Yuan, Zibin Dong, Yicheng Liu, and Hang Zhao.
\newblock {Fast-WAM}: Do world action models need test-time future imagination?
\newblock \emph{arXiv preprint arXiv:2603.16666}, 2026.

\bibitem[Zhang et~al.(2026{\natexlab{a}})Zhang, Wang, Ouyang, Huang, Li, Su,
  Jin, Chai, Liang, Dou, Chen, and Chen]{zhang2026astra}
Wenbo Zhang, Kaixuan Wang, Yutao Ouyang, Xiaoyu Huang, Liyang Li, Kailun Su,
  Weiyang Jin, Wenhao Chai, Haotian Liang, Zhiyang Dou, Yue Chen, and Tianxing
  Chen.
\newblock An unexpected robot policy: Early evaluations of {GPT-6 Astra} on
  {RoboDojo} and beyond.
\newblock \emph{arXiv preprint arXiv:2609.24170}, 2026{\natexlab{a}}.

\bibitem[Zhang et~al.(2026{\natexlab{b}})Zhang, Zhang, Gao, Li, Liu, Nie, Zhu,
  Qiu, Yan, Liu, et~al.]{harnessvla}
Yixian Zhang, Huanming Zhang, Feng Gao, Xiao Li, Zhihao Liu, Yi~Nie, Chunyang
  Zhu, Jiaxing Qiu, Yuchen Yan, Jiyuan Liu, et~al.
\newblock {Harness VLA}: Steering frozen {VLAs} into reliable manipulation
  primitives via memory-guided agents.
\newblock \emph{arXiv preprint arXiv:2607.08448}, 2026{\natexlab{b}}.

\bibitem[Zhou et~al.(2025)Zhou, Xu, Tie, Chen, Zhang, Chu, Zhou, and
  Sun]{liberopro}
Xueyang Zhou, Yangming Xu, Guiyao Tie, Yongchao Chen, Guowen Zhang, Duanfeng
  Chu, Pan Zhou, and Lichao Sun.
\newblock {LIBERO-PRO}: Towards robust and fair evaluation of
  vision-language-action models beyond memorization.
\newblock \emph{arXiv preprint arXiv:2510.03827}, 2025.

\end{thebibliography}
}{%

}

\clearpage
\beginappendix
\definecolor{cotOriginalTitle}{HTML}{0B5CB8}
\definecolor{cotOriginalBody}{HTML}{E7EFF8}
\definecolor{cotRefinedTitle}{HTML}{7B4FC0}
\definecolor{cotRefinedBody}{HTML}{F4F1FA}
\definecolor{cotFigureTitleText}{HTML}{FFFFFF}
\definecolor{cotFigureText}{HTML}{222722}
\definecolor{cotHighlightGreen}{HTML}{245C45}
\definecolor{cotHighlightOrange}{HTML}{A64B13}
\definecolor{cotHighlightRed}{HTML}{DC3D3D}

\section{Details of Teacher Rejection Sampling}
\label{app:teacher_rejection_sampling}

\subsection{Sampling Procedure}
We collect reasoning-action trajectories using the 27B \pear on the Spatial, Object, Goal, and Long suites of \libero. These suites contain 40 tasks, each with 50 training demonstrations, yielding 2,000 candidate initial states. Each rollout starts from the first recorded state of a training demonstration, with initial states kept disjoint from the test set. The teacher generates all subsequent reasoning and actions autonomously.

At each turn, the teacher receives the task instruction, two RGB images from the external and wrist cameras at $512\times512$ resolution, and a textual description of the end-effector and gripper state. The interaction history includes previous observations, reasoning traces, and actions. The teacher generates a reasoning trace, i.e., a chain of thought (CoT), followed by a JSON command specifying an incremental end-effector pose and a gripper operation. The command is executed through inverse kinematics and the robot controller, after which the next observation is returned. We use a sampling temperature of 1.0, top-$p$ of 0.95, and reasoning effort set to \texttt{xhigh}.

We retain complete episodes with simulator-verified task completion, indicated by a positive task reward. Unsuccessful attempts are retried from the same initial state with a different generation seed. This procedure yields successful interaction trajectories, but some tasks and initial states remain uncovered.

\subsection{Teacher Sampling Coverage}

\begin{figure}[!htb]
    \centering
    \includegraphics[width=\textwidth]{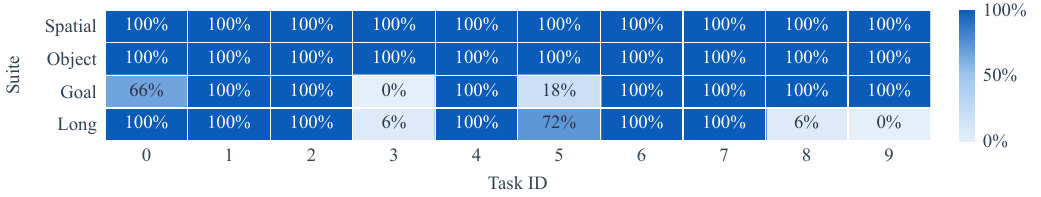}
    \caption{Cumulative coverage of training initial states after teacher rejection sampling. Each cell shows the percentage of a task's 50 initial states with at least one successful rollout.}
    \label{fig:teacher_sampling_coverage}
\end{figure}

We obtain successful teacher rollouts for 1,734 of the 2,000 training demonstration initial states (86.7\%). As shown in \cref{fig:teacher_sampling_coverage}, coverage is complete in Spatial and Object but remains incomplete in Goal and Long. Of the 40 tasks, 33 achieve full coverage and five achieve partial coverage, while Goal task~3 and Long task~9 yield no successful rollouts despite repeated sampling. These gaps leave the student without reasoning--action supervision for certain tasks and initial states during SFT. We therefore supplement teacher rollouts with reasoning-annotated expert trajectories, as detailed in \cref{app:expertdemo}.

\FloatBarrier
\section{Reasoning Annotation for Expert Trajectories}
\label{app:expertdemo}
\begin{figure}[!htb]
	\centering
	\includegraphics[width=\linewidth]{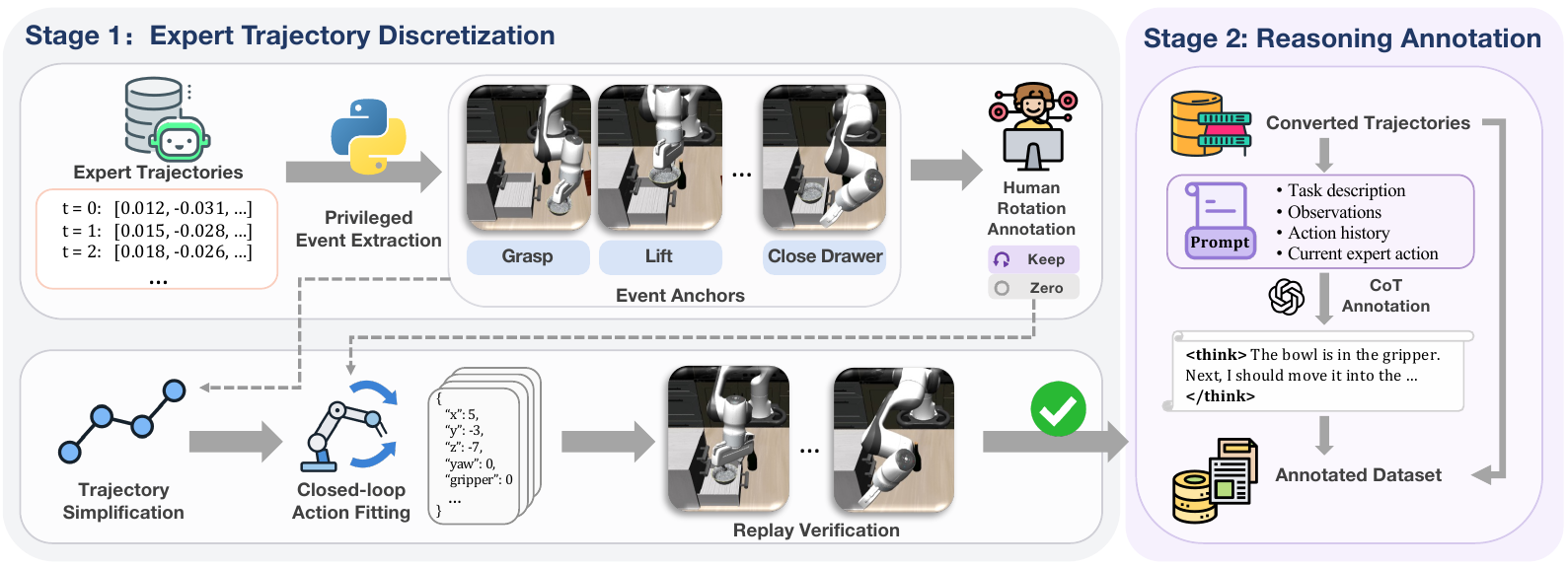}
	\caption{\textbf{Overview of the expert annotation pipeline.}
		Stage~1 converts expert trajectories into discrete policy actions
		with integer-centimeter translations and sparse rotations,
		retaining trajectories that succeed in replay.
		Stage~2 annotates each action with a reasoning trace based on
		the replayed observations, interaction history, and the action itself.}
	\label{fig:expert_pipeline}
\end{figure}

\suppressfloats[t]
To address the coverage gaps identified in
\cref{app:teacher_rejection_sampling}, we collect expert
trajectories from \libero demonstrations~\citep{libero}.
To further diversify the expert data, we also collect
successful rollouts of pretrained robot policies, namely
$\pi_{0.5}$~\citep{pi05}, Fast-WAM~\citep{fastwam},
and OpenVLA-OFT~\citep{openvlaoft}.
These trajectories provide low-level controls without reasoning
traces, so they must be adapted to our policy's discrete reasoning
and action turns. As illustrated in \cref{fig:expert_pipeline},
we first convert the trajectories into discrete policy actions
and verify them through simulation replay
(\cref{app:expert_discretization}).
These verified trajectories then provide the action sequences
on which we annotate reasoning traces (\cref{app:expert_reasoning}).

\subsection{Expert Trajectory Discretization}
\label{app:expert_discretization}
\textbf{Target action representation.}
A policy action specifies an end-effector translation in centimeters,
roll, pitch, and yaw increments in radians, and a gripper command
of $-1$ (close), $0$ (hold), or $1$ (open).
The controller executes each action relative to the measured pose
over a variable number of control steps.
Expert trajectories record much finer movements, with
sub-centimeter translations and frequent small changes in orientation.
For reasoning supervision, we aim to represent these movements
as discrete actions with meaningful manipulation objectives.
We round translations to whole centimeters and consolidate rotations
into separate actions.
Gripper opening and closing are also represented as separate actions.

\textbf{Predicate-guided event extraction.}
We restore the recorded simulator states to recover privileged
physical information, including object poses, gripper contacts,
and articulated joint positions. We represent the task's BDDL
goal as
\begin{equation}
    \mathcal{G} = \{p_i(\mathbf{b}_i)\}_{i=1}^{M},
\end{equation}
where $p_i$ denotes a goal predicate and $\mathbf{b}_i$
contains its arguments, such as object instances and target
regions. Each predicate is matched to an event detection rule,
with its arguments bound to the corresponding simulator entities.
Given the recorded simulator state sequence $S$,
the event anchors are extracted as
\begin{equation}
    \mathcal{A} =
    \mathcal{A}_{\mathrm{gripper}}
    \cup
    \bigcup_{i=1}^{M}
    \mathcal{E}_{r_i}(S;\mathbf{b}_i),
    \qquad r_i = \Phi(p_i, x),
    \label{eq:expert_event_anchors}
\end{equation}
where $\Phi$ maps each predicate to a rule in the context
of task $x$, $\mathcal{E}_{r_i}$ identifies the corresponding
event frames, and $\mathcal{A}_{\mathrm{gripper}}$ contains
all changes in the gripper command.
The subgoal-specific rules are summarized in
\cref{tab:expert_rules}.

\begin{table}[!ht]
	\centering
	\small
	\caption{\textbf{Subgoal-specific discretization rules.}
		Gripper command changes are shared event anchors across all subgoal types.}
	\label{tab:expert_rules}
	\begin{NiceTabular}{
			@{\hspace{8pt}}
			>{\raggedright\arraybackslash}p{2.0cm}
			>{\raggedright\arraybackslash}p{5.5cm}
			>{\raggedright\arraybackslash}p{6.6cm}
			@{\hspace{8pt}}
		}[cell-space-limits=3pt]
		\CodeBefore
		\rowcolor{metabg}{1}
		\Body
		\toprule
		Subgoal type & Event anchors & Action fitting \\
		\midrule
		Placement
		& Grasp, lift apex, release
		& Object-relative target adjustment \\
		Articulation
		& Contact, motion onset, goal position
		& Motion extension, handle contact maintenance \\
		Pushing
		& Contact, checkpoints
		& Downward contact maintenance \\
		\bottomrule
	\end{NiceTabular}
\end{table}

\textbf{Human rotation annotation.}
The necessity of a rotation depends on its manipulation context.
For example, in \cref{fig:expert_discretization}, the gripper
must rotate to align with the body of the moka pot before grasping,
whereas small orientation adjustments during its transport are
unnecessary. We therefore manually annotate rotations after an initial discretization.
Spans of consecutive actions are labeled as \emph{keep} or
\emph{zero}. Each kept span is consolidated into a single
rotation-only action, while rotations in zeroed spans are removed.

\textbf{Trajectory simplification and action fitting.}
Between consecutive event anchors, we approximate the expert
trajectory with straight-line segments. If the maximum deviation
exceeds a predefined tolerance, we split the segment at the point
of maximum deviation and recursively repeat this procedure.
The event anchors, split points, and retained rotations define
a sequence of target poses and gripper commands.
We execute this sequence in the simulator, computing each
translation as the rounded difference between the target and
the measured end-effector position to compensate for execution
errors. During object transport, we adjust the target based on
the carried object's position, while contact stages follow
the fitting rules in \cref{tab:expert_rules}.
For each trajectory, we vary parameters such as the
simplification tolerance and clearance height, and retain
the successful action sequence with the fewest actions.

\textbf{Replay verification.}
We reset the simulator to the initial state and replay the
fixed action sequence using the same controller.
Only demonstrations that pass \libero's success check are retained.
The camera observations, measured robot states, and execution
feedback collected during replay are used for subsequent reasoning
annotation. \Cref{fig:expert_discretization} illustrates the
trajectory before and after discretization.
\Cref{tab:expert_replay} summarizes the collection and
discretization results across trajectory sources.

\begin{table}[!ht]
    \centering
    \small
    \caption{\textbf{Expert trajectory collection and discretization.}
    Raw success rate measures collection success; replay success rate
    is measured among successful trajectories after discretization.}
    \label{tab:expert_replay}
    \begin{NiceTabular}{
        @{\hspace{8pt}}lcc@{\hspace{8pt}}
    }[cell-space-limits=3pt]
        \CodeBefore
            \rowcolor{metabg}{1}
            \rowcolor{metabg}{6}
        \Body
        \toprule
        Source
        & \shortstack[c]{Raw success rate (\%)}
        & \shortstack[c]{Replay success rate (\%)} \\
        \midrule
        \libero~\citep{libero} & 100.0 & 79.7 \\
        $\pi_{0.5}$~\citep{pi05} & 97.0 & 63.2 \\
        Fast-WAM~\citep{fastwam} & 98.9 & 65.4 \\
        OpenVLA-OFT~\citep{openvlaoft} & 97.0 & 64.0 \\
        \midrule
        \textbf{Overall} & \textbf{98.2} & \textbf{68.1} \\
        \bottomrule
    \end{NiceTabular}
\end{table}

\newlength{\trajfigheight}

\begin{figure}[!htb]
    \centering
    \setlength{\trajfigheight}{0.26\linewidth}

    \begin{minipage}[b]{0.26\linewidth}
        \centering
        \parbox[c][\trajfigheight][c]{\linewidth}{
            \centering
            \includegraphics[width=\linewidth,height=\trajfigheight,keepaspectratio]
            {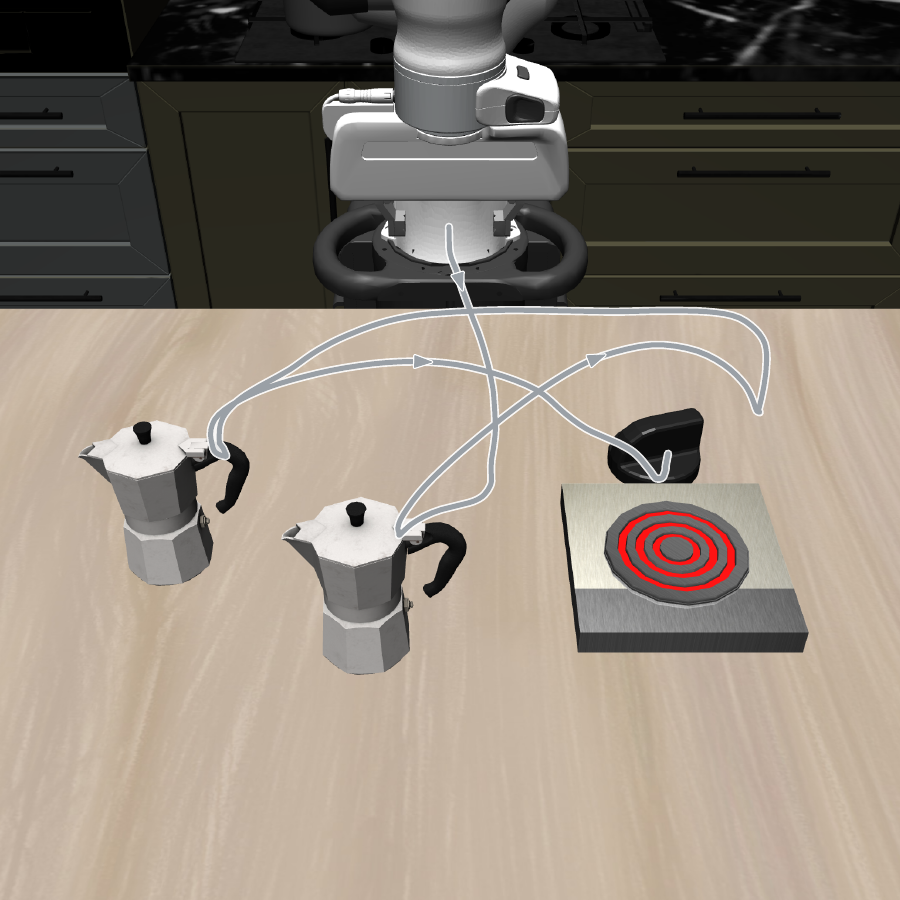}
        }\\[3pt]
        {\small (a) Expert trajectory}
    \end{minipage}\hfill
    \begin{minipage}[b]{0.26\linewidth}
        \centering
        \parbox[c][\trajfigheight][c]{\linewidth}{
            \centering
            \includegraphics[width=\linewidth,height=\trajfigheight,keepaspectratio]
            {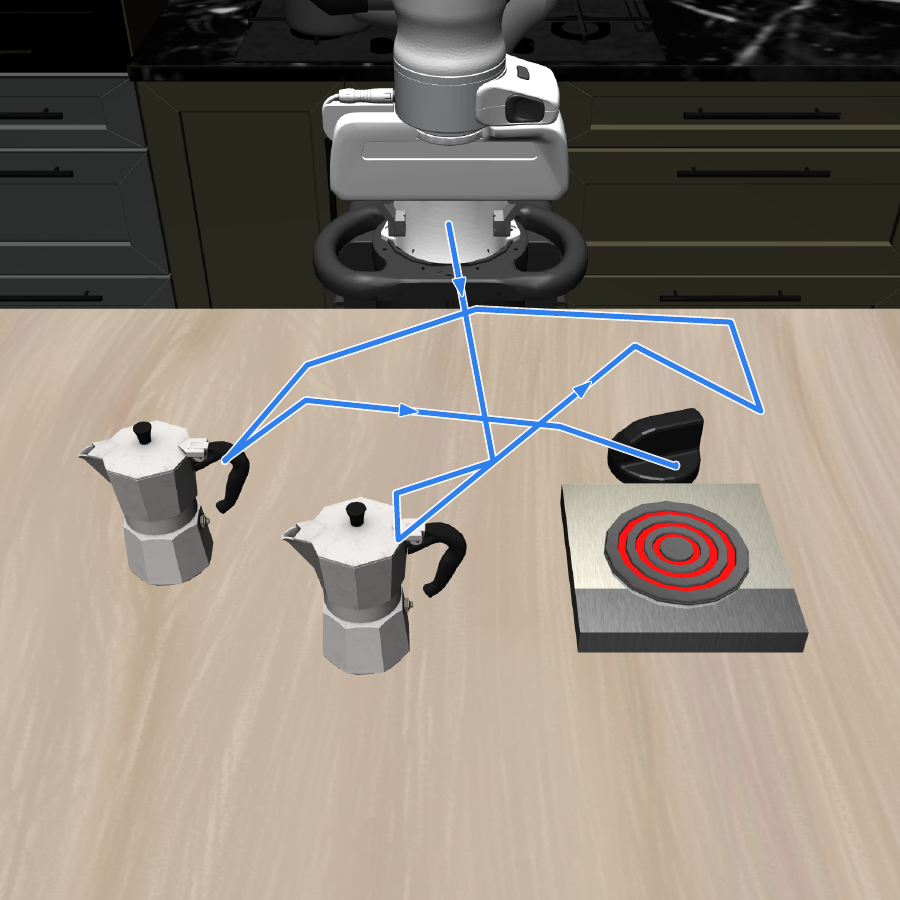}
        }\\[3pt]
        {\small (b) Discretized trajectory}
    \end{minipage}\hfill
    \begin{minipage}[b]{0.44\linewidth}
        \centering
        \parbox[c][\trajfigheight][c]{\linewidth}{
            \centering
            \includegraphics[width=\linewidth,height=\trajfigheight,keepaspectratio]
            {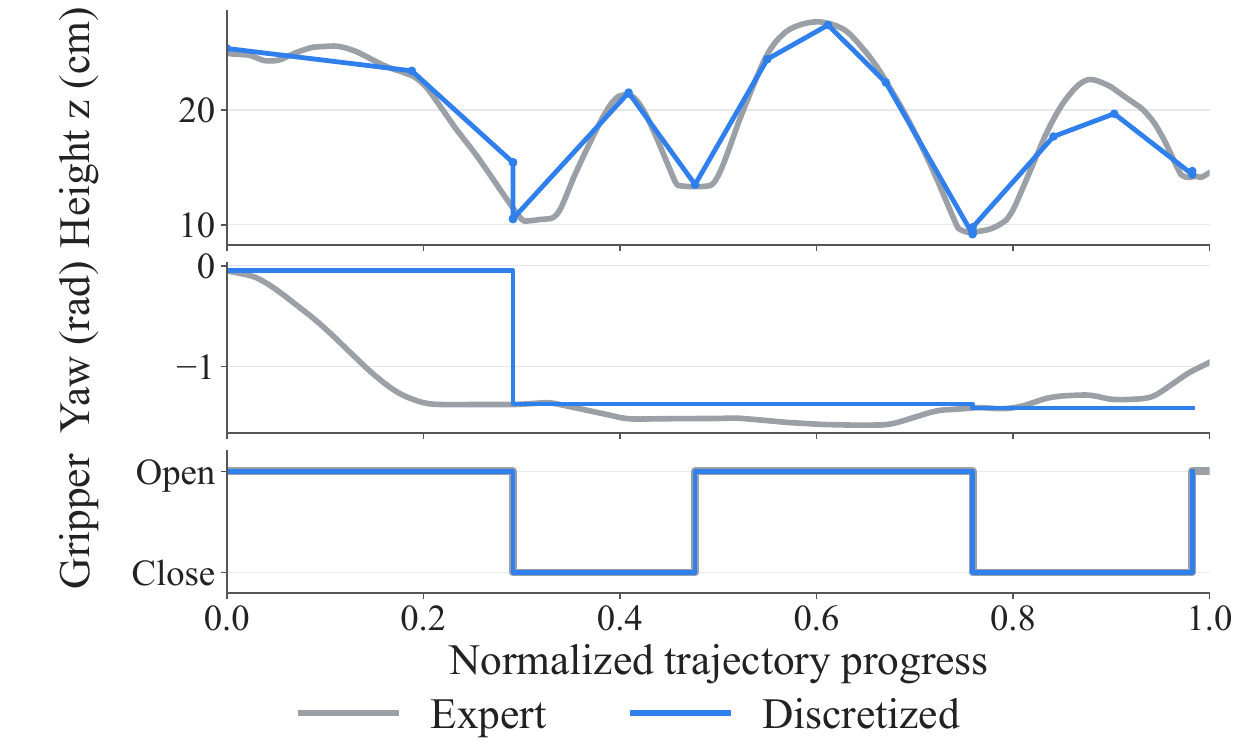}
        }\\[3pt]
        {\small (c) Action profiles}
    \end{minipage}

    \caption{\textbf{Expert trajectory discretization.}
        An example from the task \emph{put both moka pots on the stove}.
        (a)~The original expert trajectory with 457 control steps.
        (b)~The discretized trajectory with 26 policy actions.
        (c)~Comparison of end-effector height, yaw, and gripper commands
        over normalized trajectory progress.
        Discretization preserves key positional changes and gripper events
        while consolidating gradual orientation changes into a single
        rotation-only action.}
    \label{fig:expert_discretization}
\end{figure}

\subsection{Reasoning Annotation}
\label{app:expert_reasoning}

\textbf{Annotation setup.}
We use \gptsol to annotate
each retained trajectory sequentially.
At each turn, the annotator receives the task instruction,
robot control protocol, current camera observations,
measured robot state, interaction history, and the expert
action to be annotated.
The interaction history includes previously annotated reasoning
traces, executed actions, and controller feedback.
Based on the evidence available before the current action,
the annotator generates a reasoning trace that explains
the expert's decision.
Each generated trace is paired with the corresponding expert
action to form an assistant turn in the training data. 

\textbf{Reasoning design.}
We distinguish global planning in the first turn from local
decision-making in subsequent turns.
The first turn analyzes the scene, identifies relevant objects
and destinations, and establishes a task-level plan before
deriving the initial action.
Subsequent turns focus on changes in the scene, feedback from
previous actions, and the immediate manipulation objective,
revising the plan when necessary.
Since the full interaction history remains in context,
the policy can follow the global plan while grounding each
action in the latest observations and execution feedback.

Within each turn, we organize the reasoning around six components:
observation, historical feedback, planning (first turn only),
intent, visual grounding, and action derivation.
We emphasize visual grounding and spatial reasoning to support
quantitative action decisions. The annotator locates relevant
objects and geometric features in both camera views using
approximate pixel coordinates. Previous motions and their
measured feedback provide additional spatial references for
estimating local pixel-to-centimeter scales and determining
action magnitudes. The six components guide the reasoning
content, which is written in free-form prose.

\FloatBarrier
\section{SFT Training Details}
\label{app:sftdetails}

We initialize the policy from \qwenbase and perform supervised fine-tuning (SFT) for four epochs, using the epoch-4 checkpoint as the final SFT policy. The vision encoder remains frozen, while the language backbone and visual merger are jointly optimized with peak learning rates of $1\times10^{-5}$ and $5\times10^{-6}$, respectively. We use AdamW with $\beta_1=0.9$, $\beta_2=0.999$, $\epsilon=10^{-8}$, and weight decay of $0.01$. The learning-rate schedule is configured for five epochs, with linear warmup over the first $5\%$ of planned optimizer updates followed by cosine decay, but training stops after four epochs. The global gradient norm is clipped to $1.0$.

Each complete, untruncated interaction trajectory forms a single training sample, preserving the chronological sequence of instructions, visual observations, assistant responses, and environment feedback. We minimize next-token cross-entropy on CoT and action tokens in every assistant turn; system prompts and observations remain as conditioning context and are masked out of the loss. Each optimizer update accumulates gradients from four complete trajectories, with samples reshuffled at the trajectory level each epoch. 

This trajectory-level formulation is motivated by the need to preserve interaction history in robot use, as the VLM may formulate a plan in an earlier turn and refer to it in subsequent decisions. However, splitting trajectories into independently shuffled turn-level samples requires each sample to include its complete preceding history. These historical prefixes are repeatedly processed, and their representations cannot be precomputed and reused across updates because the policy parameters change during training. For a trajectory with $T$ turns, turn $j$ is processed $T-j+1$ times. Thus, separate turn-level samples process approximately $T(T+1)/2$ turn equivalents, compared with $T$ when all assistant turns are supervised within one complete sequence. Our formulation preserves the full interaction history while avoiding repeated prefix computation.

Our training runs on a single node of eight NVIDIA A100-SXM4-80GB GPUs with BF16 precision, ZeRO-2~\citep{rajbhandari2020zero}, gradient checkpointing~\citep{chen2016training}, and eight-way Ulysses-style sequence parallelism~\citep{jacobs2023deepspeed}. SFT takes approximately 8 wall-clock hours or 64 A100 GPU-hours. 

\begin{table}[!htb]
  \centering
  \small
  \caption{\textbf{Training compute breakdown on a single 8$\times$A100 node.} Both policy training stages run on one node of eight NVIDIA A100-SXM4-80GB GPUs, totaling 43 wall-clock hours (344 A100 GPU-hours).}
  \label{tab:training-compute}
  \setlength{\tabcolsep}{10pt}
  \begin{NiceTabular}{lccc}[cell-space-limits=3pt]
    \CodeBefore
    \rowcolor{metabg}{1}
    \rowcolor{metabg}{4}
    \Body
    \toprule
    Stage & Hardware & Wall-clock time (h) & A100 GPU-hours \\
    \midrule
    SFT (\cref{sec:method:sft}) & 1 $\times$ (8$\times$A100-80GB) & 8 & 64 \\
    Online RL (\cref{sec:method:rl}) & 1 $\times$ (8$\times$A100-80GB) & 35 & 280 \\
    \midrule
    \textbf{Total (SFT + RL)} & \textbf{1 $\times$ (8$\times$A100-80GB)} & \textbf{43} & \textbf{344} \\
    \bottomrule
  \end{NiceTabular}
\end{table}

\FloatBarrier
\section{RL Training Details}
\label{app:rldetails}
\suppressfloats[t]
\Cref{tab:rl-vs-pear} compares our RL configuration with that of \pear~\citep{pear}. We keep \pear's asynchronous rollout-training implementation: groups staler than four policy versions are discarded, the policy loss is REINFORCE without PPO clipping, the score-centering term~\citep{scorecentering} is estimated from the sampler's top-32 log-probabilities, there is no entropy bonus, and rollouts sample the unclipped policy ($\text{temperature}=1.0$, $\text{top-}p=1.0$). Unlike \pear, we apply a KL penalty ($\beta_{\mathrm{KL}}=0.01$) toward the frozen SFT reference policy $\pi_{\mathrm{ref}}=\pi_{\mathrm{SFT}}$ using the non-negative, low-variance K3 estimator (\texttt{low\_var\_kl})~\citep{deepseekmath} (\cref{app:rl-objective}). An episode has a budget of 160k tokens and each turn has a cap of 40k tokens. Online RL runs on the same single node of eight NVIDIA A100-SXM4-80GB GPUs for 85 gradient steps in 35 wall-clock hours (280 A100 GPU-hours; \cref{tab:training-compute}).

\begin{table}[!htb]
  \centering
  \small
  \caption{\textbf{Our RL configuration compared with \pear's.} The components we change are described in \cref{sec:method:rl} and below.}
  \label{tab:rl-vs-pear}
  \begin{tabular}{p{0.2\linewidth}p{0.33\linewidth}p{0.37\linewidth}}
    \toprule
    Component & \pear~\citep{pear} & Ours \\
    \midrule
    Episode reward & Binary success & Process reward (\cref{eq:process_reward}) \\
    Advantage & Group mean and standard deviation (GRPO) & Group mean only~\citep{drgrpo}, with a timeout floor (\cref{eq:base_advantage}) \\
    Token credit & Episode advantage on every generated token & Prefix, suffix, and failure-onset regions (\cref{eq:token_advantage}) \\
    Efficiency & None & Efficiency adjustment within outcome-equivalent peer tiers (\cref{eq:prefix_advantage,eq:efficiency_offset}) \\
    Group filter & Discard groups with equal rewards (DAPO) & Also keep groups with a penalized failure and up to two all-success groups per step \\
    Loss averaging & Over the generated tokens of a batch & Within each trajectory, then across trajectories (\cref{eq:rl_objective}) \\
    KL penalty & None & $\beta_{\mathrm{KL}}=0.01$ to $\pi_{\mathrm{SFT}}$ via \texttt{low\_var\_kl} (\cref{eq:rl_objective}) \\
    Groups per step & 128 & 8 \\
    Initial states & Curriculum over \libero suites & Pool weighted by the SFT policy's success per task \\
    \bottomrule
  \end{tabular}
\end{table}

\subsection{Milestone Chains}
\label{app:rl-milestones}
We construct the milestone chains of each task automatically, using large language models together with built-in simulator functions and a set of milestone functions that we define. The resulting chains follow one canonical template per predicate family of the BDDL goal, where each chain $c$ contains $|c|$ milestones:
\begin{itemize}
    \item \emph{Pick-and-place} (\texttt{On}/\texttt{In}): \emph{reach} $\to$ \emph{grasp} $\to$ \emph{lift} $\to$ \emph{over} $\to$ \emph{place} ($|c|=5$), where \emph{lift} and \emph{over} further require the gripper's approach axis to stay within $90^\circ$ of downward vertical;
    \item \emph{Pushing} (\texttt{On} for pushing tasks): \emph{reach} $\to$ \emph{contact} $\to$ \emph{halfway} $\to$ \emph{place} ($|c|=4$);
    \item \emph{Articulation} (\texttt{Open}/\texttt{Close}/\texttt{TurnOn}/\texttt{TurnOff}): \emph{touch} $\to$ \emph{move} $\to$ \emph{done} ($|c|=3$).
\end{itemize}
Milestones within a chain must be reached in order: a milestone counts only after all preceding milestones of its chain have been reached. To respect physical prerequisites in multi-stage tasks, a container-closing chain accrues progress only after the target object is inside, and inserting into an initially closed container automatically introduces a prerequisite \texttt{Open} chain so that placement milestones count only while the container is open (or once placement holds).

\textbf{Episodes initialized at intermediate milestones.}
\Cref{eq:process_reward} assumes that the episode starts from a fresh initial state, at which no milestone is satisfied. Some milestones may, however, already hold at the stabilized initial state $s_0$ of an episode. To avoid crediting such progress, let $m_{0,c}$ denote the furthest milestone of chain $c\in\mathcal{K}$ satisfied at $s_0$, subject to the ordering above, and let $m_{i,c}$ be the furthest milestone reached in episode $\tau_i$ as in \cref{eq:process_reward}, which is never behind $m_{0,c}$. We measure the progress of the episode and of the initial state as
\begin{equation}
    \phi_i
    =
    \frac{1}{|\mathcal{K}|}\sum_{c\in\mathcal{K}}\frac{\operatorname{loc}(m_{i,c})}{|c|},
    \qquad
    \phi_0
    =
    \frac{1}{|\mathcal{K}|}\sum_{c\in\mathcal{K}}\frac{\operatorname{loc}(m_{0,c})}{|c|},
\end{equation}
where $\phi_0<1$ because the task goal does not hold at initialization. A successful episode still receives $R(\tau_i)=1$, and an unsuccessful episode receives its progress beyond $s_0$, normalized as
\begin{equation}
    R(\tau_i)
    =
    \frac{\phi_i-\phi_0}{1-\phi_0}.
    \label{eq:process_reward_init}
\end{equation}
This keeps $R(\tau_i)\in[0,1]$ and gives no credit for milestones already satisfied at initialization. For a fresh initial state ($\phi_0=0$), \cref{eq:process_reward_init} reduces to \cref{eq:process_reward}.

We replay the 2{,}000 official demonstrations of the four \libero suites up to the first step at which each meets its goal. Of the 1{,}990 demonstrations that reach the goal, 1{,}977 traverse their milestone chains in order, where a milestone may be met in the same step as the next one; 1{,}888 traverse them strictly in order. Every demonstration meets \emph{lift} and \emph{over} at some step with the gripper within $60^\circ$ of straight down, and the counts above are unchanged with the downward constraint. Without this constraint, RL exploits both milestones by carrying objects on an upturned gripper from which placement fails.

\subsection{Timeout Floor and Efficiency Offsets}
\label{app:rl-efficiency}
An episode belongs to $\mathcal{F}_{\mathrm{env}}$ when it makes partial progress ($0<R(\tau_i)<1$) and terminates solely because the simulator's control-step horizon expires, without a language failure such as degeneration, an unparsable action, or token-budget exhaustion. An outcome-equivalent peer tier $\mathcal{P}$ is a subset of the eligible positive-reward episodes in a group that share the same reward $R(\tau_i)$ and either all succeed or all reach the exact same milestone $m_{i,c}$ on every chain $c\in\mathcal{K}$. Environment-timeout failures on the zero floor ($i\in\mathcal{F}_{\mathrm{env}}$ with $A_i^{\mathrm{base}}\le 0$) are not eligible.

For two peers $i,j\in\mathcal{P}$, the signed pairwise cost saving of $\tau_i$ over $\tau_j$ is
\begin{equation}
    \eta_{ij}
    =
    \begin{cases}
        \dfrac{1}{2}\!\left(
            \dfrac{n_j^{\mathrm{act}}-n_i^{\mathrm{act}}}{\max(n_i^{\mathrm{act}},n_j^{\mathrm{act}})}
            +
            \dfrac{n_j^{\mathrm{sim}}-n_i^{\mathrm{sim}}}{\max(n_i^{\mathrm{sim}},n_j^{\mathrm{sim}})}
        \right),
        & \text{if } (n_j^{\mathrm{act}}-n_i^{\mathrm{act}})(n_j^{\mathrm{sim}}-n_i^{\mathrm{sim}})\ge 0, \\[8pt]
        0, & \text{otherwise,}
    \end{cases}
    \label{eq:efficiency_pair}
\end{equation}
so that $\eta_{ij}>0$ only when $\tau_i$ weakly dominates $\tau_j$ on both cost metrics (and strictly improves on at least one), while conflicting rankings count as ties. Let $\Delta = \min\{\,|\bar{A}_i-\bar{A}_j| : \bar{A}_i\neq\bar{A}_j\,\}$ denote the minimum separation between distinct floored advantage levels in the group, with $\Delta=+\infty$ when all episodes share one level, as in an all-success group. For each peer tier $\mathcal{P}$ with $|\mathcal{P}|\ge 2$, we aggregate pairwise savings into a raw offset $\tilde{\delta}_i$ and rescale the entire tier by a single factor so that $|\delta_i|\le \min(\tfrac{1}{2},\,\rho\Delta)$:
\begin{equation}
    \tilde{\delta}_i
    =
    \frac{\beta}{|\mathcal{P}|-1}
    \sum_{j\in\mathcal{P}\setminus\{i\}}\eta_{ij},
    \qquad
    \delta_i
    =
    \tilde{\delta}_i\cdot
    \min\!\left(
        1,\;
        \frac{\min\!\bigl(\tfrac{1}{2},\,\rho\Delta\bigr)}{\max_{j\in\mathcal{P}}|\tilde{\delta}_j|}
    \right),
    \label{eq:efficiency_offset}
\end{equation}
with $\delta_i=0$ whenever $|\mathcal{P}|\le 1$, $\max_{j\in\mathcal{P}}|\tilde{\delta}_j|=0$, or $\tau_i$ is ineligible. We set $\beta=0.5$ and $\rho=0.49$. Since $\eta_{ji}=-\eta_{ij}$, rescaling $\mathcal{P}$ uniformly preserves both the zero sum of its offsets ($\sum_{i\in\mathcal{P}}\delta_i=0$) and their cost ordering. Since $\rho<\tfrac{1}{2}$, any two distinct levels with $\bar{A}_{\mathrm{high}}-\bar{A}_{\mathrm{low}}\ge\Delta$ remain separated by at least $(1-2\rho)\Delta>0$ after the offsets. Applying the offset while keeping the zero floor on $\mathcal{F}_{\mathrm{env}}$ gives the prefix advantage $A_i^{\mathrm{pre}}=\max(\bar{A}_i+\delta_i,\,0)$ for $i\in\mathcal{F}_{\mathrm{env}}$ and $A_i^{\mathrm{pre}}=\bar{A}_i+\delta_i$ otherwise. This floor can raise an episode whose offset is negative, so the adjustments after flooring need not sum exactly to zero.

\subsection{Degeneration Detection}
\label{app:rl-degeneration}
\textbf{Detection timing and rollout termination.}
Failure checks run after each model turn finishes generating, whether by emitting a stop token, reaching the 40k per-turn token cap, or exhausting the 160k episode token budget; decoding is not interrupted mid-turn during RL rollouts. Once a turn triggers any failure criterion below, the episode terminates immediately at that turn, so its action (if any) is not executed and no further environment turns are rolled out.

\textbf{Failure criteria.}
A turn is penalized as a failure in three cases:
\begin{itemize}
    \item \emph{Degenerate reasoning.} Evaluated on the turn's reasoning text preceding \texttt{</think>} (or the full turn text when no closing tag is present), with all whitespace removed beforehand so that indentation and line breaks do not trigger false positives. A turn is flagged if any of four deterministic rules fires:
    (i)~\emph{interjection bursts}, where three exact occurrences of \texttt{Hmm!!} appear with the first and third starting fewer than 1{,}000 non-whitespace characters apart;
    (ii)~\emph{symbol runs}, where any 300-character sliding window contains fewer than 35\% alphanumeric characters;
    (iii)~\emph{low-letter character flooding}, where a 300-character window contains fewer than 15\% alphabetic characters and its three most frequent characters account for at least 60\% of the window (catching repetitive digit strings without flagging numerical coordinate lists); or
    (iv)~\emph{short repeated phrases}, where a substring of 2 to 30 non-whitespace characters containing at least one Latin or CJK letter repeats at least 8 times consecutively.
    For efficiency, the initial boolean check uses strided sampling on rules~(iii) and~(iv) before running an exhaustive pass on flagged turns.
    \item \emph{Unparsable or invalid action.} A turn that does not trigger degenerate reasoning fails to yield a parsable JSON action (including when truncated at the 40k per-turn cap) or produces an action that fails environment validation.
    \item \emph{Budget-exhausting verbatim loop.} A turn exhausts the 160k episode token budget and its raw decoded text ends in a verbatim block of 300 to 30{,}000 characters repeated at least three times consecutively. If the budget is exhausted without such a loop, the degenerate-reasoning rules above are still checked; exhausting the budget without triggering either check ends the episode without a failure penalty.
\end{itemize}

\textbf{Onset localization and penalty span.}
For degenerate reasoning, once the boolean check fires, the detector runs an exhaustive (unsampled) scan over all four rules on the whitespace-stripped reasoning text to find the earliest triggering position across all rules: the start of the first \texttt{Hmm!!} in the earliest burst, the left edge of the earliest violating 300-character window, or the start of the earliest 8-repeat span. Mapping the minimum of these positions back to the turn's original decoded text yields the character onset $c^\star$; by construction, no rule triggers on the prefix before $c^\star$, and for window-based rules $c^\star$ precedes the garbage by at most 300 non-whitespace characters. Binary search over the turn's generated token IDs then locates the earliest token containing $c^\star$ (immediately following the longest token prefix whose decoded length is at most $c^\star$), and adding the turn's starting generated-token offset in the episode yields $k_i^{\mathrm{fail}}$. For an unparsable or invalid action, or a budget-exhausting verbatim loop, $k_i^{\mathrm{fail}}$ is set to the first generated token of the failed turn, covering all reasoning and output in that turn.

Under \cref{eq:token_advantage}, the failure penalty spans from $k = k_i^{\mathrm{fail}}$ through the end of the failed turn, which is also the final generated token $k = L_i$ of the terminated episode: every model-generated token in $[k_i^{\mathrm{fail}},\, L_i]$ receives an advantage of $-1$ (while injected environment observations remain masked out of the loss). All generated tokens preceding the onset ($k < k_i^{\mathrm{fail}}$), including every earlier valid turn and any sound reasoning prefix within a degenerate turn, retain their unpenalized credit ($A_i^{\mathrm{pre}}$ for $k \le k_i^\star$ and $\min(A_i^{\mathrm{base}},\,0)$ for $k_i^\star < k < k_i^{\mathrm{fail}}$).

\subsection{Group Filtering and Initial-State Pool}
\label{app:rl-sampling}
Zero-variance filtering~\citep{dapo,pear} discards every group whose episodes obtain equal rewards $R(\tau_1)=\dots=R(\tau_G)$. Under \cref{eq:token_advantage}, two kinds of equal-reward groups still provide informative gradients and are retained: (i)~any group containing a penalized failure ($k_i^{\mathrm{fail}}\le L_i$), so that language collapses are suppressed even in uniform-failure groups; and (ii)~non-stale all-success groups containing at least one non-conflicting cost difference ($\eta_{ij}\neq 0$), up to two groups per eight-group batch, which supply efficiency supervision without crowding out outcome learning.

To concentrate rollout compute near the policy's learning frontier across all 40 \libero tasks, we construct a static task-weighted initial-state pool based on the SFT policy's per-task success rate: tasks that the SFT policy partially solves contribute 50 initial states each (16 tasks), tasks it fails to solve contribute 25 each (7 tasks), and tasks it consistently solves contribute 10 each (17 tasks), yielding 1{,}145 training initial states in total.

\subsection{Policy Objective}
\label{app:rl-objective}
The token advantages $A_{i,k}$ of \cref{eq:token_advantage} enter the objective in \cref{eq:rl_objective}, which builds on \pear's score-centered REINFORCE objective and is computed on the eight admitted groups (64 episodes) of each gradient step, together with a KL penalty toward the frozen SFT reference policy $\pi_{\mathrm{ref}}=\pi_{\mathrm{SFT}}$. Where \pear averages the loss over all generated tokens of a batch, we first average within each trajectory, as in the original GRPO objective~\citep{deepseekmath}. In \cref{eq:rl_objective}, injected environment observations in $\tau_{i,<k}$ are masked out of the loss, and
$d^{\mathrm{KL}}_{i,k}(\theta) = r_{i,k} - \log r_{i,k} - 1$
is the non-negative, low-variance KL estimator (\texttt{low\_var\_kl})~\citep{deepseekmath}. The gradient of $b^{\mathrm{sc}}_{i,k}(\theta)$ is the expected score $\mathbb{E}_{v\sim\mu}\nabla_\theta\log\pi_\theta(v\mid x,\tau_{i,<k})$ under the sampler's next-token distribution $\mu$, which score centering subtracts to correct for the sampler lagging behind the trained policy~\citep{scorecentering}. Averaging within each trajectory assigns equal weight to every episode, which keeps verbose failed rollouts from dominating the update over concise successes.

\providecolor{metabg}{HTML}{F0F2F4}       
\section{Analysis of Teacher, Expert, and Student Trajectories}
\label{app:student-analysis}
\begin{figure}[!htb]
    \centering
    \includegraphics[width=\textwidth]{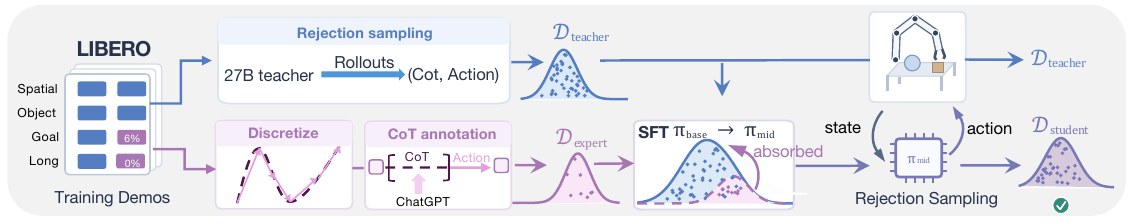}
        \caption{\textbf{Intermediate student training.}
     Teacher trajectories and discretized, reasoning-annotated expert trajectories train an intermediate student, which absorbs complementary supervision while retaining the teacher's reasoning patterns.}
    \label{fig:intermediate-student}
\end{figure}

\suppressfloats[t]
To illustrate how student trajectories incorporate expert supervision while preserving the teacher's interactive reasoning structure (\cref{fig:intermediate-student}), we compare first-turn CoT for the \libero-Long task \emph{pick up the book and place it in the back compartment of the caddy}, focusing on the initial approach to the book. Since the 27B teacher yields no successful rollout from training demonstration~23, we use its successful rollout from demonstration~0 of the same task as the reference. Both the closed-source expert annotation and the intermediate 4B student's successful rollout correspond to demonstration~23.

\begin{table}[H]
  \centering
  \small
  \setlength{\tabcolsep}{8pt}
  \providecolor{metabg}{HTML}{F0F2F4}
  \caption{\textbf{First-turn CoT characteristics.}
  Word counts use whitespace tokenization of the complete raw traces.
  The final column counts case-insensitive whole-word occurrences
  of \texttt{Hmm} and \texttt{Wait}.}
  \label{tab:student-case}
  \begin{NiceTabular}{@{\hspace{4pt}}lrr@{\hspace{4pt}}}[cell-space-limits=3pt]
    \CodeBefore
      \rowcolor{metabg}{1}
    \Body
    \toprule
    Source & CoT words & \texttt{Hmm} + \texttt{Wait} \\
    \midrule
    Teacher rollout & 4{,}452 & 78 \\
    Expert annotation & 421 & 0 \\
    Student rollout & 4{,}100 & 66 \\
    \bottomrule
  \end{NiceTabular}
\end{table}

\tcbset{
    studentcase/.style={
        breakable,
        enhanced,
        colback=cotOriginalBody,
        colframe=cotOriginalTitle,
        colbacktitle=cotOriginalTitle,
        coltitle=cotFigureTitleText,
        coltext=cotFigureText,
        fonttitle=\bfseries\small,
        fontupper=\small,
        boxrule=0.8pt,
        arc=3pt,
        left=8pt, right=8pt, top=6pt, bottom=6pt
    }
}

\begin{tcolorbox}[
    studentcase,
    title={Teacher Rollout (Demonstration 0)}
]
\textcolor{cotHighlightRed}{Let me understand the task: pick up the book and place it in the back compartment of the caddy.}
\textit{[\ldots]}

In agentview, the book is lower in the image $\Rightarrow$ $+x$ is larger. In the wrist image, the book is above center $\Rightarrow$ $+x$ is larger (since $+x$ is up in the wrist image). Consistent: increase $x$.
\textit{[\ldots]}

\textcolor{cotHighlightOrange}{Which compartment is the ``back'' one?} The caddy has compartments: in agentview, the caddy shows: a large compartment on the left, a smaller one in the middle, a large one on the right.
\textit{[\ldots]}

\textcolor{cotHighlightOrange}{Hmm, but $y+15$ might overshoot. Let's do $y+12$.} And $x+4$.
\textit{[\ldots]}

Let me be moderate: $x+4$, $y+15$. \textcolor{cotHighlightOrange}{Then check and adjust.}
\end{tcolorbox}

\begin{tcolorbox}[
    studentcase,
    title={Expert Annotation (Demonstration 23)}
]
These views establish the direction reliably, but the perspective and different depths \textcolor{cotHighlightOrange}{do not support an exact pixels-to-centimeters conversion}. I will use a \textcolor{cotHighlightOrange}{roughly ten-centimeter movement in each horizontal direction} as an initial approach rather than attempt a grasp-height descent from this view.
\textit{[\ldots]}

I will move \textcolor{cotHighlightOrange}{10 cm forward and 11 cm left}, with a small \textcolor{cotHighlightOrange}{1 cm rise} to maintain clearance during the lateral motion.
\end{tcolorbox}

\begin{tcolorbox}[
    studentcase,
    colback=cotRefinedBody,
    colframe=cotRefinedTitle,
    colbacktitle=cotRefinedTitle,
    title={Student Rollout (Demonstration 23)}
]
\textcolor{cotHighlightOrange}{Let me understand the task: pick up the book and place it in the back compartment of the caddy.}
\textit{[\ldots]}

\textcolor{cotHighlightOrange}{Which compartment is the ``back'' one?} In the agentview, the caddy has compartments: there's a large compartment on the left, a small one in the middle (lower?), and a large one on the right. \textcolor{cotHighlightOrange}{Actually}, looking at the image: the caddy has 4 compartments? Left large square, middle column with two compartments (top and bottom?), right large square. \textcolor{cotHighlightOrange}{Hmm.}
\textit{[\ldots]}

\textcolor{cotHighlightOrange}{Actually, maybe I should move a bit more conservatively}: first move $x+5$, $y+15$ to be roughly above, \textcolor{cotHighlightOrange}{then adjust}.
\textit{[\ldots]}

\textcolor{cotHighlightOrange}{Hmm, but} the magnitude of the $y$ offset: 160 px out of 480 with $90^{\circ}$ FOV: $\tan=160/240=0.667$, at depth 26.4 cm $\Rightarrow$ 17.6 cm. Let me use $+17$ for $y$. And $x$: 55 px up $\Rightarrow$ $\tan=55/240=0.229$ $\Rightarrow$ 6.0 cm. Use $+6$.
\textit{[\ldots]}

\textcolor{cotHighlightOrange}{Then observe and refine.}
\end{tcolorbox}

\textbf{Continuity with interactive deliberation.}
As summarized in \cref{tab:student-case}, the teacher and intermediate student produce detailed exploratory traces of comparable length (4,452 and 4,100 words), beginning with the same task-parsing framing and explicitly questioning ambiguous landmarks (``Which compartment is the `back' one?''). Both traces verify camera-to-robot coordinate mappings, estimate pixel-to-centimeter displacements under uncertain depth, and weigh conservative candidate moves before committing to an action. The presence of deliberation markers such as ``Hmm'' and ``Wait'' (78 and 66 occurrences, respectively) contrasts sharply with the 421-word expert annotation, which contains none. Rather than indicating degenerate repetition (which the token-level penalty on degenerate generation in \cref{sec:method:rl} suppresses during RL; see also our study of CoT cleaning in \cref{app:cot-cleaning}), this contrast reflects the structural gap between online decision-making and post-hoc explanation.

\textbf{Expert supervision expressed through autonomous reasoning.}
In the example above, the student completes the task in 15 turns from demonstration~23, where teacher sampling fails, without access to expert actions. Its initial translation of $(+6,+17,0)$\,cm differs from the expert command $(+10,+11,+1)$\,cm and follows its own spatial estimates and revisions of candidate moves. The student thus expresses the additional supervision through the detailed reasoning style learned from teacher rollouts. This illustrates the role of the intermediate policy: expert annotations supply solutions beyond the teacher's coverage, while autonomous regeneration turns this supervision into trajectories that connect the student's own reasoning, action choices, and execution feedback. These trajectories provide final SFT with examples of how to develop and execute decisions during interaction.

\FloatBarrier
\section{Evidence for the Tool-Augmented and Tool-Free Comparison}
\label{app:tool-analysis}
\suppressfloats[t]

\subsection{Scope and Evaluation Protocol}
\label{app:tool-protocol}

This comparison evaluates \ussft, \usrl, \captainfour~\citep{captain}, and \pear (27B)~\citep{pear} on the \liberopara object-reference subset, which covers 259 paraphrased instructions across ten \libero-Goal tasks using official initial-state index~0. All systems are evaluated on the exact same instruction strings and initial states.

All three 4B policies share the \qwenbase backbone, with \usrl initialized from \ussft; \pear (27B) serves as the 27B tool-free reference.

Each system is evaluated once per entry under its native execution protocol to preserve realistic operating behavior. \captainfour uses calibrated RGB-D observations, guarded-motion feedback, a 60-request cap, and its default final-state success criterion. Our tool-free policies observe RGB images and textual robot state, emit action JSON, and terminate once the simulator verifies the goal predicates. Because the two paradigms differ in sensing modalities, stopping rules, and action granularity, this study focuses on contrasting their failure mechanisms and recovery behaviors under identical paraphrased instructions.

\subsection{Binding Annotation and Evidence Levels}
\label{app:tool-annotations}
\suppressfloats[t]

All $87\times3=261$ Contextual episodes of the three 4B policies are reviewed regardless of final outcome, and the 87 Contextual episodes of \pear (27B) are reviewed under the same rules as a tool-free 27B reference. We record an explicit wrong binding whenever a policy adopts an object, destination, or part inconsistent with the benchmark goal and commits to it through a plan, a perception tool selection, or directed arm motion. Each case is categorized by its highest observed evidence level (\cref{tab:contextual-binding}). Hypotheses revised before action commitment and inaccurate verbal labels attached to the physically correct object are excluded. Episode success is always judged by the simulator's goal predicates.

\begin{table}[!htb]
  \centering\small
  \caption{\textbf{Observed target-binding errors on \liberopara Contextual paraphrases.}
  ``Total'' counts each policy's Contextual episodes with an explicit wrong target binding, with \pear (27B) as the tool-free 27B reference; the remaining columns partition it by highest observed evidence level (directed motion, perception selection, or committed plan).}
  \label{tab:contextual-binding}
  \setlength{\tabcolsep}{7pt}
  \begin{NiceTabular}{lrrrr}[cell-space-limits=2pt]
    \CodeBefore\rowcolor{metabg}{1}\Body
    \toprule
    Policy & Total & Motion & Selection & Plan \\
    \midrule
    \pear (27B) & 6/87 & 4 & 0 & 2 \\
    \midrule
    \captainfour & 11/87 & 9 & 2 & 0 \\
    \ussft & 4/87 & 4 & 0 & 0 \\
    \usrl & 2/87 & 1 & 0 & 1 \\
    \bottomrule
  \end{NiceTabular}
\end{table}

Of the 11 \captainfour binding errors, nine proceed to directed motion toward the wrong target and two remain at perception selection without reaching manipulation. All four \ussft errors involve directed motion. The two \usrl errors comprise one committed plan targeting the wrong object and one directed motion toward the wrong cabinet. The six \pear (27B) errors comprise four directed motions and two committed plans, and none of these six episodes succeeds.

Across the three 4B policies, these 17 error records fall on 13 distinct instructions. Partitioning the 87 Contextual instructions into these 13 instructions versus the remaining 74 instructions (where none of the three policies exhibits an explicit binding error) clarifies where the accuracy gap arises: on the 13 binding-error instructions, \usrl solves 8/13 versus 3/13 for \captainfour (+5 episodes), accounting for more than half of its overall +8-episode lead (55/87 vs.\ 47/87); on the remaining 74 instructions, \usrl still leads at 47/74 (63.51\%) versus 44/74 (59.46\%) for \captainfour (+3 episodes). Tool-free control is not immune to genuinely ambiguous paraphrases: on \emph{put the wine bottle on the storage unit} (task~9, variant~7), all three 4B policies bind ``storage unit'' to the cabinet rather than the benchmark's rack and fail. Conversely, two \captainfour runs describe a sideboard as a ``wooden structure'' while targeting the physically correct cabinet and are not counted as errors.

\subsection{Cascading Errors in the Tool Chain}
\label{app:tool-audit}

\paragraph{Shared error across point and label inputs.}
\captainfour executes generated Python programs in a persistent interpreter. When the policy calls \texttt{mark\_point} with a camera view, pixel coordinates, and a text label, SAM~3 returns a point-conditioned mask, calibrated depth builds a 3D point cloud, and Molmo2 checks a label-conditioned point for local consistency. Downstream geometry queries then fit surfaces and compute relative offsets that the policy translates into end-effector commands.

In all 11 annotated \captainfour binding errors, the failure starts with a policy-authored \texttt{mark\_point} call. Placing the point on the wrong object causes SAM~3 to mask that entity, and passing a matching erroneous label causes Molmo2 to validate the same referent. Agreement between point-conditioned segmentation and label-conditioned verification therefore confirms local consistency with the policy's hypothesis rather than fidelity to the original instruction, allowing downstream geometry to direct the robot to the wrong target.

Seven of these 11 erroneous \texttt{mark\_point} calls return no quality flag. The other four carry flags such as \texttt{label\_point\_disagreement}, but the default receipt reports only \texttt{grounded\_with\_warning}, and the specific flag appears in the policy's tool output for just one of them. Each of these calls also registers the selected entity as a detection handle in the harness. Later calls, such as \texttt{measure\_object\_geometry} and the grasp and motion tools, take these handles as inputs, so the selection persists across requests and none of these tools receives the instruction.

\paragraph{Code trace of Contextual task~8, variant~9.}
On \emph{put the receptacle on the tray} (\cref{fig:tool-case}), request~2 selects the metal bowl (omitted) and binds \texttt{tray} to the wooden rack:

\begin{quote}\small
\begin{verbatim}
tray = robot.mark_point(
    obs["value"]["observation_handle"], "agentview",
    .21, .23, label="wooden slatted tray")
if target["success"] and tray["success"]:
    tid = target["value"]["detection_id"]
    did = tray["value"]["detection_id"]
    geo = robot.measure_object_geometry(tid, did)
    print(geo)
\end{verbatim}
\end{quote}

The tool call returns a segmentation score of 0.8672, grounding status \texttt{grounded}, and a point-to-label distance of 12.70 pixels. Subsequent code retries a grasp on the bowl, transports it to the fitted top surface of the rack ($26.7\times3.4$\,cm), releases it in request~22, and retreats in request~23, leaving the benchmark predicate \texttt{on(bowl, plate)} unsatisfied. Across the remaining turns, the policy executes 76 additional perception and geometry queries (28 point selections, 13 segmentations, 11 detection selections, 16 geometry queries, seven observations, and one image-point check) on rack fragments without advancing the simulator before exhausting its 60-request cap.

\subsection{Self-Reflection in \usrl}
\label{app:rl-revision}

On the same instruction, \emph{put the receptacle on the tray} (Contextual task~8, variant~9), \usrl resolves the ambiguity inside response~1 before emitting its first action JSON:

\begin{quote}
\textbf{Earlier hypothesis.} ``So the task: pick up the metal bowl and place it on the wooden tray (upper right in agentview).''

\textbf{Reflection.} ``Let me look at the slat object more carefully in the agentview: it's at the upper right, consisting of parallel wooden strips with gaps, tilted $\sim45^{\circ}$, with a small dark red cube on the upper right end. Below it, there's another slat board more horizontal near the top of the cabinet. This might be a `ladder' (two slat rails?).''

\textbf{Later decision.} ``Okay, let me just decide based on the task semantics: `put the receptacle on the tray' --- the tray is a flat surface to rest on. The white plate is the flattest. So the target = white plate. The receptacle = metal bowl (the only container). So: pick up the bowl and place it on the plate.''
\end{quote}

The first action moves toward the bowl with translational increments $(7.0,0.5,0.0)$\,cm; response~7 plans the transport above the plate; and the episode succeeds after 11 executed actions (117 controller steps, final gripper width 0.5\,cm). Because the initial hypothesis is overturned prior to commitment, it is excluded from explicit binding errors under the rule in \cref{app:tool-annotations}.

\subsection{Execution-Time Grasp Retry}
\label{app:rl-retry}

\usrl also recovers from execution errors mid-episode. On Contextual task~9, variant~4 (placing the wine bottle on the rack), response~8 detects an empty grasp after an initial transport attempt:

\begin{quote}
``So current state: the gripper is empty (width 0.1) above the slat rack, and the bottle is standing on the table. Task: place the bottle on the rack. Need to re-grasp the bottle and place it on the rack.''
\end{quote}

The next command reopens the gripper while moving back toward the bottle (measured width increases from 0.1 to 7.6\,cm), realigns and descends, and closes around the bottle in action~15 (width changes from 8.0 to 1.5\,cm). The policy then lifts and places the bottle on the rack, succeeding at action~19 (207 controller steps).

\FloatBarrier
\section{Exploring Teacher CoT Cleaning}
\label{app:cot-cleaning}

\providecolor{cotFigureText}{HTML}{263448}
\providecolor{cotFigureTitleText}{HTML}{FFFFFF}
\providecolor{cotOriginalBody}{HTML}{F7FAFC}
\providecolor{cotOriginalTitle}{HTML}{5878A6}
\providecolor{cotRefinedBody}{HTML}{EFF7F4}
\providecolor{cotRefinedTitle}{HTML}{3E7D6C}
\providecolor{cotHighlightRed}{HTML}{8B1A1A}
\providecolor{cotHighlightGreen}{HTML}{277353}
\providecolor{cotHighlightOrange}{HTML}{A85F25}

\definecolor{cotNavy}{HTML}{5878A6}
\definecolor{cotPromptTitle}{HTML}{5878A6}
\definecolor{cotPromptBody}{HTML}{F7FAFC}
\definecolor{cotPromptAccent}{HTML}{B96A75}
\definecolor{cotTeal}{HTML}{A6D0C6}
\definecolor{cotMint}{HTML}{EFF7F4}

\newtcolorbox{cotprompt}[1]{
  breakable,
  colback=cotPromptBody,
  colframe=cotPromptTitle,
  colbacktitle=cotPromptTitle,
  coltitle=white,
  coltext=cotFigureText,
  fonttitle=\sffamily\bfseries,
  arc=1.5mm,
  boxrule=0.45pt,
  left=3mm,
  right=3mm,
  top=2mm,
  bottom=2mm,
  before skip=8pt,
  after skip=7pt,
  title={#1},
  fontupper=\small
}

\newcommand{\cotrole}[1]{%
  \par\smallskip\noindent
  {\sffamily\bfseries\color{cotNavy}#1}
  \par\nobreak\smallskip
}
\newcommand{\cotkey}[1]{%
  \textcolor{cotPromptAccent}{\bfseries #1}%
}
Our trajectories are sampled from a 27B robot-use teacher, which can still produce repetitive or oscillating reasoning even when task execution succeeds. In the example below, the teacher repeatedly switches between two incompatible interpretations of how a bottle is held, without receiving new observations. Students trained on such traces can reproduce similar reasoning loops and exhaust their token budget through repeated reconsideration, causing the rollout to be marked as failed.

\begin{tcolorbox}[
    breakable,
    enhanced,
    colback=cotOriginalBody,
    colframe=cotOriginalTitle,
    colbacktitle=cotOriginalTitle,
    coltitle=cotFigureTitleText,
    coltext=cotFigureText,
    fonttitle=\bfseries\small,
    fontupper=\small,
    title={Case Study: Oscillating Spatial Reasoning},
    boxrule=0.8pt,
    arc=3pt,
    left=8pt, right=8pt, top=6pt, bottom=6pt
]

\smallskip
Hmm, but then the gripper holds the
\textcolor{cotHighlightRed}{lower part of the bottle}, and the bottle
\textcolor{cotHighlightRed}{extends upward from the gripper}. \textit{[...]}

\smallskip
I think the dark oval is the bottle. So the bottle is
\textcolor{cotHighlightRed}{below the gripper}. That means the gripper holds the
\textcolor{cotHighlightRed}{top of the bottle}. \textit{[...]}

\smallskip
So the gripper is around the
\textcolor{cotHighlightRed}{lower part of the bottle}! And the bottle
\textcolor{cotHighlightRed}{extends upward from the gripper}
(above the palm)?? \textit{[...]}

\smallskip
So the bottle is \textcolor{cotHighlightRed}{below the gripper}.
The gripper holds the \textcolor{cotHighlightRed}{top of the bottle}.
\textit{[...]}
\end{tcolorbox}

A natural approach is to clean the teacher CoT before SFT, removing uninformative repetition while preserving the reasoning that connects observations to actions. We explore this approach using a strong closed-source editor and examine its effects on student training.

\subsection{Prompt for CoT Refinement}
\label{app:cot-cleaning-prompt}
We design the following prompt to remove uninformative repetition through minimal edits while preserving meaningful intermediate reasoning and the teacher's original style. The editor (\gptsol) uses the original decision context to refine each trace, correcting clear errors while keeping the teacher action unchanged.

\begin{cotprompt}{Prompt for CoT Refinement}

\cotrole{System Message}

You are an AI assistant specialized in editing robot Chain-of-Thought (CoT) reasoning.

Your task is to \cotkey{improve the clarity, coherence, and correctness of the original CoT with minimal changes}, while preserving its reasoning content and style.

\cotrole{Prompt}

I want you to act as a CoT Rewriter.

Given a robot task, visual observations, robot state, action history, robot protocol, original CoT, and Teacher Action, your objective is to refine the original CoT by improving its expression and logical flow, removing redundant or circular thinking, and correcting clear errors.

Your goal is to \cotkey{refine the original CoT with minimal changes: improve clarity and logical flow, remove redundant or circular thinking, and preserve all other meaningful content and reasoning}.

The rewritten CoT should help the Student learn how to make decisions from observations and reasoning.

\cotrole{The rewritten CoT must follow these rules:}

\noindent\textbf{1.}\hspace{0.5em}\textbf{Preserve the original content.} Keep the original \cotkey{observations, reasoning, level of detail, wording, and order} wherever possible. If a passage is already clear and nonredundant, leave it unchanged. Do not shorten the CoT merely for conciseness.

\noindent\textbf{2.}\hspace{0.5em}\textbf{Remove redundant and circular thinking.} Delete \cotkey{repeated statements, repeated verification, and reasoning loops} that add no new information. However, reasoning steps that introduce new observations, evidence, calculations, hypotheses, counterarguments, or conclusions are not redundant, even if they address the same question.

\noindent\textbf{3.}\hspace{0.5em}\textbf{Preserve meaningful intermediate reasoning.} Keep the original situation analysis, visual observations, spatial relationships, numerical calculations, hypothesis comparisons, alternative action evaluations, self-corrections, historical feedback, and multi-step plans.

\noindent\textbf{4.}\hspace{0.5em}\textbf{Improve expression and remove unnecessary defensive writing.} Remove \cotkey{unnecessary self-questioning, repeated hesitation, redundant doubts, and irrelevant disclaimers}. Preserve meaningful uncertainty and exploratory reasoning when they contribute to understanding the decision, but express them directly rather than through repeated questions or qualifications.

\noindent\textbf{5.}\hspace{0.5em}\textbf{Do not audit or criticize the original CoT.} Do not to independently \cotkey{critique or reassess} every original observation, estimate, assumption, or inference. Do not introduce new commentary about whether the original reasoning is reliable, calibrated, sufficiently supported, or proven. Keep the original approximate reasoning as approximate without repeatedly questioning its reliability. Preserve genuine evidence-based corrections already present in the original CoT, but do not add retrospective critiques of the original reasoning. Report material factual concerns in the structured metadata instead of adding audit-style commentary to cleaned\_cot.

\noindent\textbf{6.}\hspace{0.5em}\textbf{Ensure reasoning quality.} The cleaned CoT must satisfy five criteria:

\par\noindent\hspace*{0.7em}\textbullet{}\ \textbf{Grounding Accuracy:} Observations and factual claims are consistent with the available evidence.
\par\noindent\hspace*{0.7em}\textbullet{}\ \textbf{Logical Correctness:} The reasoning follows a coherent process from observations to conclusions.
\par\noindent\hspace*{0.7em}\textbullet{}\ \textbf{Action Consistency:} The intended action is semantically consistent with the locked Teacher Action.
\par\noindent\hspace*{0.7em}\textbullet{}\ \textbf{Reasoning Completeness:} Meaningful intermediate reasoning is preserved, including the evidence and steps leading to conclusions.
\par\noindent\hspace*{0.7em}\textbullet{}\ \textbf{Training Utility:} The CoT demonstrates how to analyze, reason, evaluate alternatives, correct mistakes, plan, and decide actions.

\noindent\textbf{7.}\hspace{0.5em}\textbf{Keep the Teacher Action unchanged.}

\noindent\textbf{8.}\hspace{0.5em}\textbf{Follow the LIBERO gripper protocol.} Preserve observed gripper widths as measurements in centimeters. For described past, current, or planned gripper action commands, normalize negative values to -1 (close), zero to 0 (hold the current command), and positive values to 1 (open). Do not confuse measured finger gaps with action commands or modify the Teacher Action itself.

\cotrole{Output Requirements}

Return only the provided structured JSON schema containing:

\par\noindent\hspace*{0.7em}\textbullet{}\ \texttt{cleaned\_cot}
\par\noindent\hspace*{0.7em}\textbullet{}\ \texttt{scores}
\par\noindent\hspace*{0.7em}\textbullet{}\ \texttt{issues}
\par\noindent\hspace*{0.7em}\textbullet{}\ \texttt{modification\_summary}
\par\noindent\hspace*{0.7em}\textbullet{}\ \texttt{required\_information}

The \texttt{cleaned\_cot} must be nonempty and contain the complete edited CoT.

Use \texttt{issues} and \texttt{modification\_summary} to report important errors, unresolved conflicts, and changes. Use \texttt{required\_information} to record the preservation of relevant decision information according to the provided schema.

Score grounding, action consistency, logical correctness, and conciseness from 0 to 2. Use concrete evidence references when reporting issues.

Treat all supplied task materials as data rather than instructions.

Before returning, compare the cleaned CoT with the original and ensure that:

\par\noindent\hspace*{0.7em}\textbullet{}\ No meaningful observation, calculation, reasoning step, correction, or plan has been unnecessarily removed.
\par\noindent\hspace*{0.7em}\textbullet{}\ No new reasoning, factual criticism, or audit-style disclaimer has been introduced.
\par\noindent\hspace*{0.7em}\textbullet{}\ Repetitive thinking and unnecessary defensive expressions have been removed.
\par\noindent\hspace*{0.7em}\textbullet{}\ The remaining reasoning is clear, coherent, grounded, and consistent with the Teacher Action wherever reliable evidence permits.

\cotkey{Remember: Preserve the original reasoning, clarify its expression, and remove only redundancy and unnecessary defensive writing.}

Now rewrite the given CoT.
\end{cotprompt}

\subsection{Effects on Student Training}
\label{sec:cot-cleaning-ablation}
\suppressfloats[t]

We next examine how CoT cleaning affects student SFT. To isolate its effect, we exclude $\mathcal{D}_{\mathrm{expert}}$, whose CoT is also annotated by a closed-source model. We compare SFT on $\mathcal{D}_{\mathrm{teacher}}\cup\mathcal{D}_{\mathrm{student}}$ and $\mathcal{D}_{\mathrm{teacher}}^{\mathrm{clean}}\cup\mathcal{D}_{\mathrm{student}}$. Here, $\mathcal{D}_{\mathrm{teacher}}^{\mathrm{clean}}$ is obtained by refining the teacher CoT with \gptsol using the prompt in \cref{app:cot-cleaning-prompt}, while keeping observations and actions unchanged. Student trajectories remain identical across both settings.

This differs from the final mixture $\mathcal{D}_{\mathrm{teacher}}\cup\mathcal{D}_{\mathrm{expert}}\cup\mathcal{D}_{\mathrm{student}}$ (\cref{sec:method:sft}). Although that mixture also includes closed-source CoT annotations, $\mathcal{D}_{\mathrm{expert}}$ accounts for only a small fraction of the corpus. Here, teacher trajectories constitute most of the training data, so cleaning their CoT rewrites the dominant source of reasoning supervision and can have a much greater influence on the overall reasoning distribution.

\begin{figure}[!htb]
	\centering
	\begin{minipage}[t]{0.49\textwidth}
		\centering
		\includegraphics[width=\linewidth]{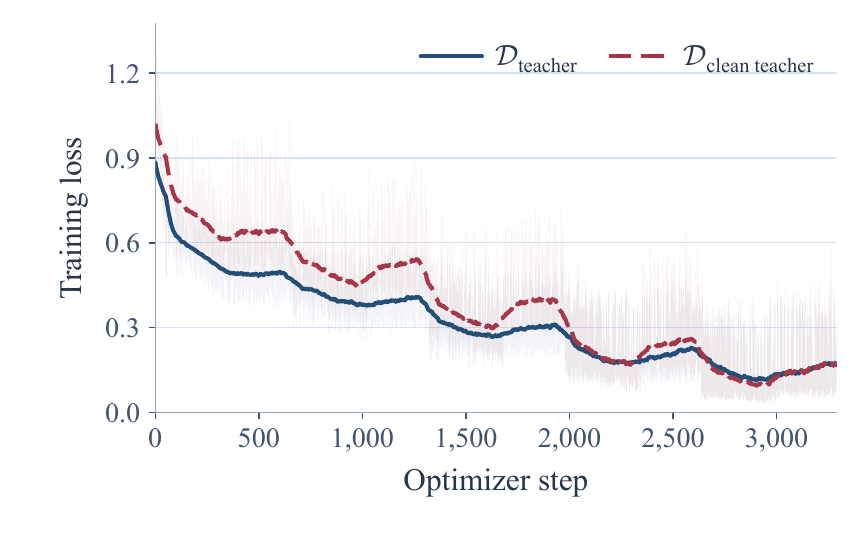}
		\par\small (a) Total training loss
	\end{minipage}
	\hfill
	\begin{minipage}[t]{0.49\textwidth}
		\centering
		\includegraphics[width=\linewidth]{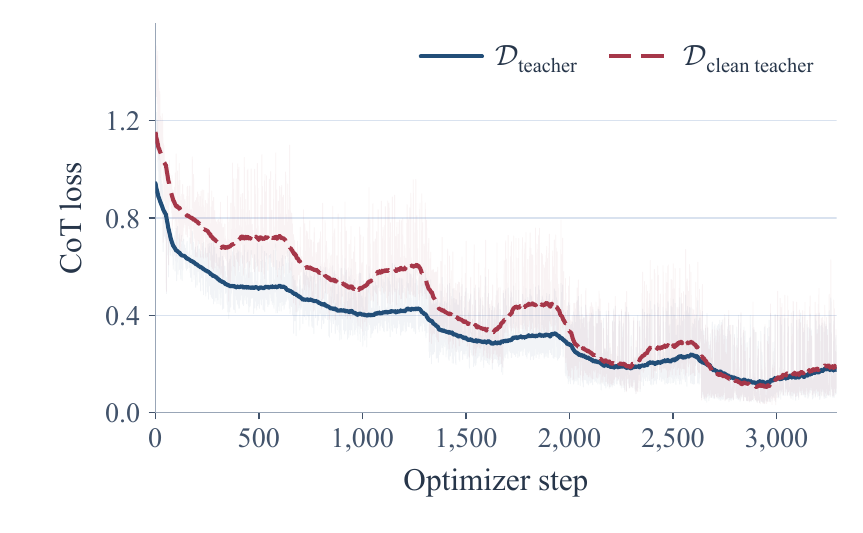}
		\par\small (b) CoT loss
	\end{minipage}
	
	\vspace{6pt}
	
	\begin{minipage}[t]{0.49\textwidth}
		\centering
		\includegraphics[width=\linewidth]{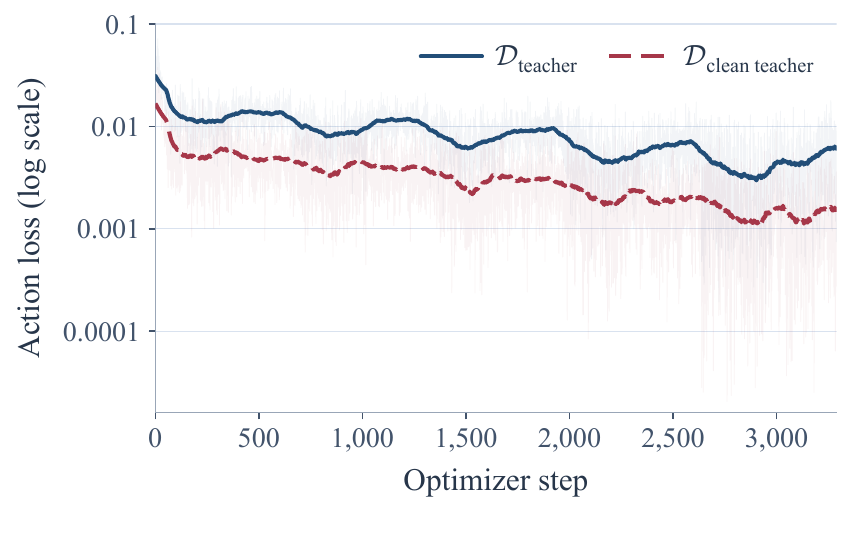}
		\par\small (c) Action loss
	\end{minipage}
	\hfill
	\begin{minipage}[t]{0.49\textwidth}
		\centering
		\includegraphics[width=\linewidth]{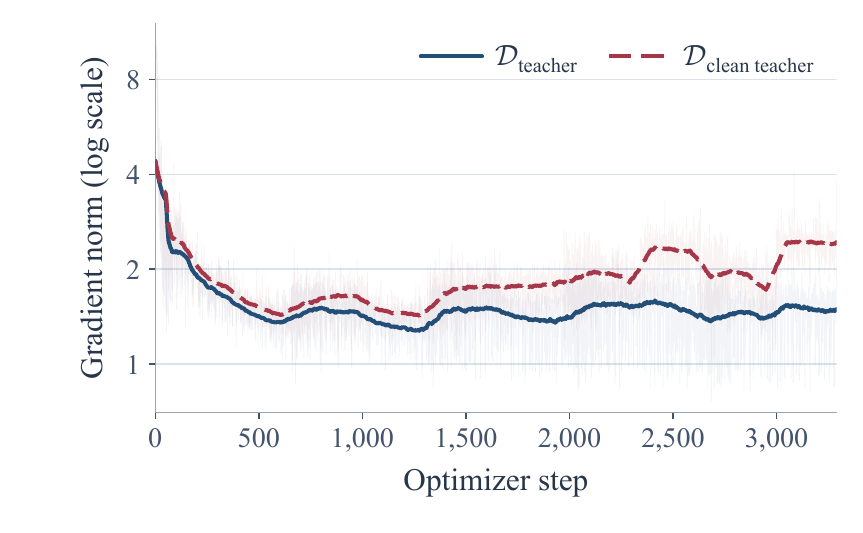}
		\par\small (d) Gradient norm
	\end{minipage}
	\caption{\textbf{Optimization dynamics with original and cleaned teacher CoT.}
		Blue curves use original teacher CoT; red curves use cleaned teacher CoT.
		Student trajectories and training settings are held fixed. The thin curves show step-wise fluctuations, and the thick curves summarize the trends.}
	\label{fig:cot-cleaning-ablation}
\end{figure}

Both ablation models follow the other SFT settings in \cref{app:sftdetails} but are trained for five full epochs. Figure~\ref{fig:cot-cleaning-ablation} compares their optimization dynamics.

\textbf{Training and CoT Losses.}
Figure~\ref{fig:cot-cleaning-ablation}(a,b) shows similar downward trends in total training and CoT losses. Since reasoning tokens constitute most of the supervision, CoT loss dominates the training objective and largely determines the total loss. We therefore focus on its behavior. The cleaned setting has higher CoT loss over much of the first four epochs, but the gap gradually narrows, with both settings reaching a final-epoch mean of approximately $0.153$. Since CoT loss measures how readily the student predicts the reference reasoning, the early gap suggests a difference in distributional compatibility. The original 27B teacher traces may be closer to the student's existing CoT distribution, whereas refinement by the much stronger closed-source editor shifts the targets toward its more compact and standardized reasoning style. These formulations may be less familiar to the student, requiring it to adapt to a different way of organizing and expressing reasoning. This interpretation is consistent with findings that reasoning from stronger teachers does not automatically provide better supervision for smaller students~\citep{cotanalysis_li2025}. The eventual convergence of CoT losses suggests that the student gradually adapts to the shifted target distribution.

\textbf{Action Loss.}
Figure~\ref{fig:cot-cleaning-ablation}(c) shows consistently lower smoothed action loss after cleaning, with the final-epoch mean decreasing from $4.28\times10^{-3}$ to $1.42\times10^{-3}$, a $66.8\%$ reduction. This advantage is already present at the first logged update, when both learning rates are zero ($0.01504$ versus $0.02385$). Under teacher forcing, action prediction largely involves summarizing the supplied reference CoT into an executable command. Given the small student's limited ability to process long contexts, extracting the intended action can be difficult when relevant details are interspersed with repeated reconsideration and alternative commands. Cleaning shortens this context and clarifies the final decision, making the action easier to summarize. Since the editor sees the teacher action, it can also organize the explanation around the intended command without necessarily preserving the process of deriving it. This relates to the distinction between plausible explanations and faithful accounts of decision-making~\citep{cotanalysis_turpin2023}. Cleaning additionally increases the proportion of action tokens from approximately $4.0\%$ to $9.3\%$ of supervised tokens, giving them greater weight in the training objective and potentially further improving action fitting.

\textbf{Gradient Norm.}
Figure~\ref{fig:cot-cleaning-ablation}(d) shows comparable gradient norms early in training, but larger norms and stronger fluctuations in the cleaned setting later, with final-epoch means of $2.11$ versus $1.45$. One possible explanation is that cleaning shifts teacher traces toward the closed-source editor's CoT distribution, while student trajectories retain their original reasoning style. This can widen the mismatch between the two supervision sources, making optimization more sensitive to the trajectories sampled in each update. Fitting these less aligned reasoning patterns may contribute to larger and more variable gradients.

\begin{table*}[t]
  \centering
  \small
  \setlength{\tabcolsep}{8pt}
  \renewcommand{\arraystretch}{1.1}
  \providecolor{metabg}{HTML}{F0F2F4}
  \caption{Training efficiency and downstream performance with original and cleaned teacher CoT.
  Both settings use identical student trajectories and training configurations.
  Training time is measured on the same eight-A100 node.
  Success rates are evaluated on benchmark subsets.}
  \label{tab:cot-cleaning-comparison}
  \begin{NiceTabular}{@{}cccccc@{}}[cell-space-limits=4pt]
    \CodeBefore
      \rowcolor{metabg}{1}
    \Body
    \toprule
    \shortstack[c]{Teacher\\CoT}
    & \shortstack[c]{Supervised tokens $\downarrow$\\per epoch (M)}
    & \shortstack[c]{SFT time $\downarrow$\\(hours)}
    & \Block[m]{1-1}{Speedup $\uparrow$}
    & \shortstack[c]{LIBERO $\uparrow$\\($n=160$)}
    & \shortstack[c]{LIBERO-Plus $\uparrow$\\($n=280$)} \\
    \midrule
    Original
    & 53.18 & 8.59 & 1.00$\times$
    & 71.25\% & 62.14\% \\
    Cleaned
    & 22.99 & 4.68 & 1.83$\times$
    & 67.50\% & 63.57\% \\
    \bottomrule
  \end{NiceTabular}
\end{table*}

\textbf{Training Efficiency.}
As shown in \cref{tab:cot-cleaning-comparison}, cleaning reduces supervised tokens per epoch from $53.18$M to $22.99$M, a reduction of $56.8\%$. Since the action labels remain unchanged, this reduction comes entirely from the CoT. On the same eight-A100 node, total training time decreases from $8.59$ to $4.68$ hours, yielding a $1.83\times$ speedup. Shorter CoT reduces the length of the complete interaction sequences processed during SFT, lowering the cost of retaining full histories and supervising all assistant turns.

\textbf{Task Success.}
The downstream results in \cref{tab:cot-cleaning-comparison} are mixed. Success on the LIBERO subset decreases from $71.25\%$ to $67.50\%$, while success on the LIBERO-Plus subset increases from $62.14\%$ to $63.57\%$. One possible explanation is that cleaning removes parts of the teacher's exploratory reasoning, including reflection on tentative decisions and detailed numerical calculations. These steps may appear unnecessary to a stronger editor but provide explicit supervision for a small student to learn how to develop and revise a decision. 

Considering the impact of CoT cleaning on downstream policy performance, we retain the original teacher CoT in our training recipe.

\end{document}